\documentclass[10pt,twocolumn,letterpaper]{article}
\PassOptionsToPackage{table}{xcolor}

\usepackage{cvpr}              % To produce the CAMERA-READY version
\usepackage{amsmath,amsfonts,bm}

\def\eqref#1{equation~\ref{#1}}
\def\1{\bm{1}}

\DeclareMathAlphabet{\mathsfit}{\encodingdefault}{\sfdefault}{m}{sl}
\SetMathAlphabet{\mathsfit}{bold}{\encodingdefault}{\sfdefault}{bx}{n}

\usepackage{amsthm}
\newtheorem{proposition}{Proposition}
\usepackage{microtype}

\definecolor{bestred}{RGB}{247,204,204}
\definecolor{secondred}{RGB}{252,225,225}
\definecolor{thirdred}{RGB}{254,242,242}
\newcommand{\best}{\cellcolor{bestred}}
\newcommand{\secondbest}{\cellcolor{secondred}}
\newcommand{\thirdbest}{\cellcolor{thirdred}}

\usepackage{marvosym}
\newcommand{\corresponding}{\text{\Letter}}

\definecolor{cvprblue}{rgb}{0.21,0.49,0.74}
\definecolor{deltaRed}{HTML}{98212B}
\usepackage[pagebackref,breaklinks,colorlinks,allcolors=cvprblue]{hyperref}

\def\confName{CVPR}
\def\confYear{2027}

\title{Delta3R: Delta Memory for Streaming 3D Reconstruction}
\author{%
Yang Liu$^{1,2,5,*\dagger}$\quad Zhenwei Wang$^{5,*}$\quad Yijia Guo$^{3,5,\dagger}$\quad Pengfei Wang$^{4,5,\dagger}$\\
Chenjie Cao$^{5}$\quad Junta Wu$^{5}$\quad Penghao Zhao$^{5}$\quad Jinhao Zhang$^{5}$\\
Junran Peng$^{6}$\quad Tengfei Wang$^{5,\ddagger\corresponding}$\quad Chunchao Guo$^{5,\corresponding}$\quad Zhaoxiang Zhang$^{1,2,\corresponding}$\\[4pt]
{\small $^{1}$NLPR, MAIS, Institute of Automation, Chinese Academy of Sciences}\\
{\small $^{2}$University of Chinese Academy of Sciences \quad $^{3}$Peking University}\\
{\small $^{4}$Hong Kong Polytechnic University \quad $^{5}$Tencent \quad $^{6}$University of Science and Technology Beijing}\\[6pt]
{\normalsize\bfseries\href{https://dekuliutesla.github.io/delta3r.github.io/}{\textcolor{deltaRed}{Delta3R Project Page}}}
}

\makeatletter
\g@addto@macro\@maketitle{%
  \iftoggle{cvprfinal}{\vspace{-12pt}}{}%
  \noindent\begin{minipage}{\textwidth}
    \centering
    \includegraphics[width=\linewidth]{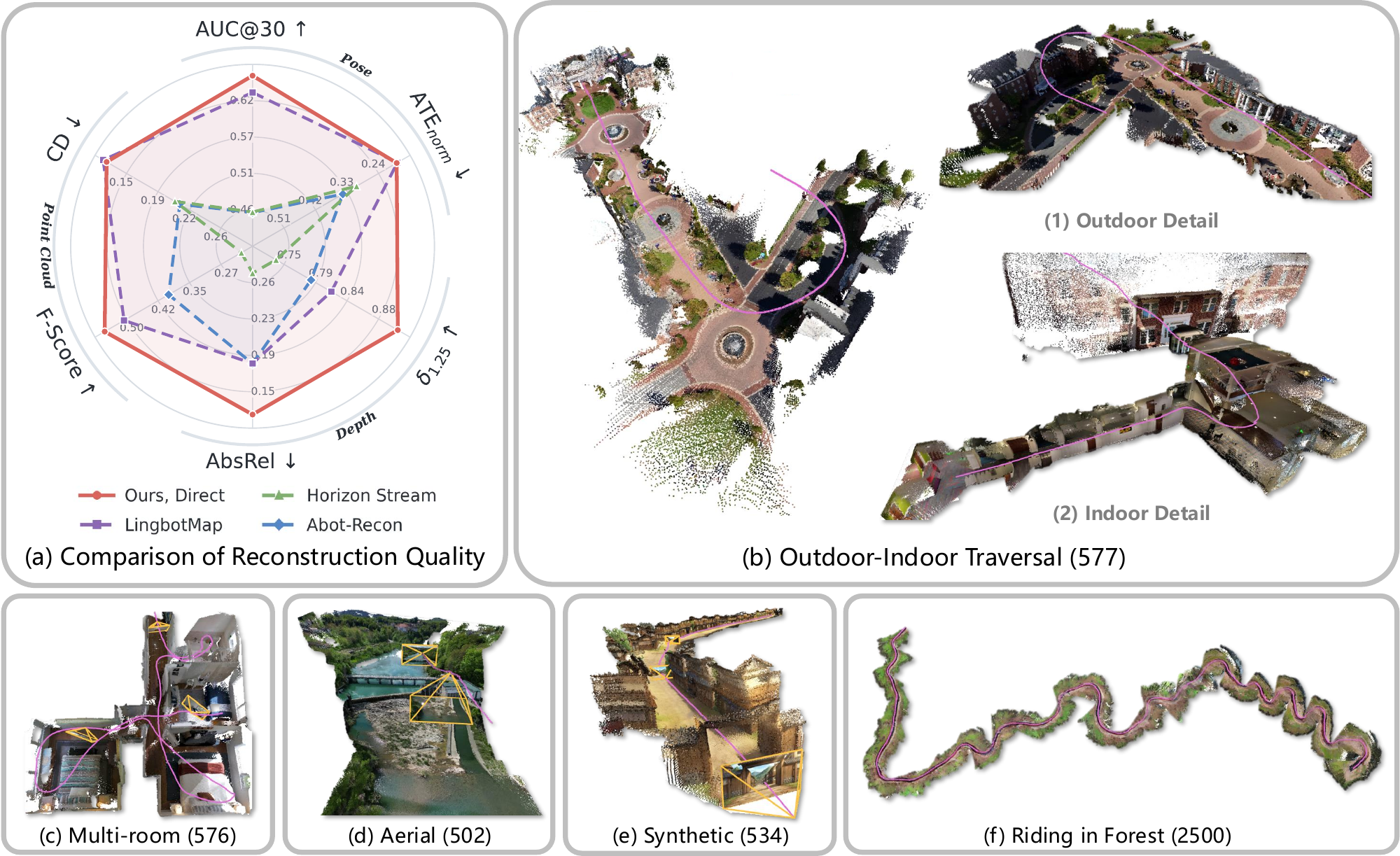}
    \captionsetup{type=figure,skip=4pt}
    \caption{\textbf{Reconstruction performance of Delta3R.} (a) Quantitative comparison of Delta3R in Direct mode with streaming baselines across pose, depth, and point-cloud metrics. (b--f) Point-cloud reconstructions in Visual Odometry mode across diverse scenarios: outdoor--indoor traversal, multi-room exploration, aerial views, synthetic scenes, and a 2,500-frame forest cycling sequence. \textcolor[RGB]{226,111,216}{\textbf{Magenta}} curves indicate estimated camera trajectories, and colored frustums mark selected camera poses. Numbers in parentheses denote the number of input frames.}
    \label{fig:teaser}
  \end{minipage}\par
  \vspace{8pt}
}
\makeatother

\begin{document}
\maketitle
\iftoggle{cvprfinal}{%
  \begingroup
  \renewcommand{\thefootnote}{\ensuremath{*}}%
  \footnotetext{Equal contribution.\quad $^{\ddagger}$Project lead.\quad $^{\corresponding}$Corresponding authors.\\
    $^{\dagger}$Work done during an internship at Tencent Hunyuan.}%
  \endgroup
}{}
% !TeX root = ../main.tex
% !TEX root = ../main.tex
\begin{abstract}
Streaming 3D reconstruction recovers camera poses and scene geometry online from video streams. Its central challenge is to preserve long- and short-range geometric evidence with bounded memory and per-frame computation, while limiting error accumulation over long sequences. To address this challenge, we present Delta3R, a streaming reconstruction model built around \textbf{Frame-wise Delta Attention (FDA)}. FDA jointly updates a fixed-size recurrent state using all tokens in an incoming frame, with content-adaptive write strengths. This frame-wise delta rule enables bidirectional intra-frame interaction while preserving cross-frame causality. Equipped with the bespoke chunkwise update implementation, it reduces module-level peak memory by approximately 40\% compared with token-wise KDA. Anchored sliding-window attention complements recurrent memory with local correspondence, while intermediate camera supervision and residual relative pose refinement support geometric feature learning and trajectory estimation. On the extended SpatialBench Dense benchmark covering 119 scenes from 16 datasets, Direct Mode already surpasses competing streaming and optimization-based methods in AUC@30, depth accuracy, and point-cloud F-Score, improving these metrics by 2.6, 9.7, and 4.6 percentage points, respectively, over the strongest competing result for each metric. Additional reconstruction results are presented in the supplementary videos.
\end{abstract}

% !TeX root = ../main.tex
% !TEX root = ../main.tex
\section{Introduction}
\label{sec:introduction}

Recovering camera motion and dense 3D geometry from streaming video is fundamental to robotics, autonomous driving, and embodied intelligence. Recent feed-forward models~\citep{wang2025vggt,lin2025depth3recoveringvisual} avoid conventional per-scene optimization, but their bidirectional global attention requires future observations and incurs quadratic complexity with sequence length. Online deployment instead demands causal processing with bounded history storage and per-frame computation~\citep{chen2026geometric,han2026revisitinglocalcontextlonghorizon}. Meeting these constraints raises a fundamental challenge: preserving and refining geometric evidence over long video streams without retaining all past observations.

Geometric evidence can remain valuable long after its initial observation, while new views may resolve ambiguities or correct earlier estimates. A bounded memory must therefore be both persistent enough to preserve long-range evidence and adaptive enough to refine it as new views arrive. Existing streaming approaches face different trade-offs in meeting these requirements. Windowed and cache-based transformers manage historical context through feature selection, eviction, or compression~\citep{chen2026geometric,han2026revisitinglocalcontextlonghorizon,yuan2026infinitevggtvisualgeometrygrounded}, potentially discarding geometric evidence that remains useful over long horizons. Recurrent models maintain compact, adaptively updated states~\citep{wang2025continuous,chen2025long3r,zheng2026ttsa3rtrainingfreetemporalspatialadaptive}, demonstrating the feasibility of consolidating history without retaining all past features, while leaving room to explore more structured and computationally efficient update mechanisms. Test-time-training methods consolidate history through online adaptation~\citep{Chen2026TTT3R,zhang2026loger,Xie_2026_CVPR}, but introduce additional optimization costs during inference. These approaches highlight the importance of memory mechanisms that combine long-term retention, adaptive correction, and efficient streaming updates.

Inspired by the success of delta-rule memories in language modeling~\citep{yang2024parallelizing,yang2025gated,kimiteam2025kimilinearexpressiveefficient}, we present \textbf{Delta3R}, centered on \emph{Frame-wise Delta Attention (FDA)} for adaptive geometric memory. FDA combines learned retention with error-corrective writes to preserve and revise geometric evidence within a fixed-size recurrent state. Crucially, streaming reconstruction requires causality across frames, but not among spatial tokens within a frame. FDA exploits this distinction by jointly updating memory using all tokens' key--value reconstruction errors from the current frame, allowing every query to access the jointly updated state without future-frame information. Our bespoke chunkwise updates further enable efficient inference, improving module-level latency and memory over token-wise KDA (\cref{subsec:method:fda:efficiency}).

To complement long-range memory, Delta3R uses anchored sliding-window attention (ASA) to provide recent-view correspondences and an anchor-based scale reference~\citep{chen2026geometric}. Beyond memory integration, accurate reconstruction also benefits from appropriate regression target and supervision design. We therefore introduce Intermediate Camera Supervision (ICS), encouraging geometry-informative features by reusing the camera head to supervise camera and register tokens from an intermediate layer. Finally, the Residual Relative Pose Head refines relative poses derived from pretrained absolute-pose predictions through learned residual corrections, reusing pretrained decoder weights while simplifying the learning task.

Extensive experiments on SpatialBench Dense~\citep{peng2026spatialbenchspatialfoundationmodel}, augmented with Oxford Spires~\citep{tao2025spires} to encompass 119 scenes across 16 datasets, demonstrate the effectiveness of Delta3R in streaming 3D reconstruction. Without additional optimization or loop closure, Delta3R in \emph{Direct Mode} achieves state-of-the-art depth estimation and point-cloud F-Score, outperforming the strongest competing methods by 22.7\% in AbsRel and 9.1\% in F-Score, while also improving relative-pose AUC@30 by 4.1\% (\cref{tab:experiment:sota}). An optional \emph{Visual Odometry (VO) Mode}, incorporating window resets, Sim(3) stitching, and loop closure, further improves global trajectory accuracy and supports reconstruction over extremely long sequences, as shown in \cref{fig:teaser}.

Our contributions are summarized as follows:
\begin{itemize}
\item We propose Frame-wise Delta Attention (FDA), a recurrent geometric memory mechanism that enables joint frame-wise error-corrective updates, together with an efficient chunkwise implementation.
\item We develop Delta3R, a streaming 3D reconstruction framework that integrates long-range memory with local geometric context, enhanced geometric supervision, and residual pose refinement for accurate reconstruction.
\item We establish state-of-the-art performance on the extended SpatialBench Dense benchmark (16 datasets, 560 frames per scene), while demonstrating efficient memory scaling to long video sequences.
\end{itemize}
\begin{figure*}[t]
\centering
\includegraphics[width=\textwidth]{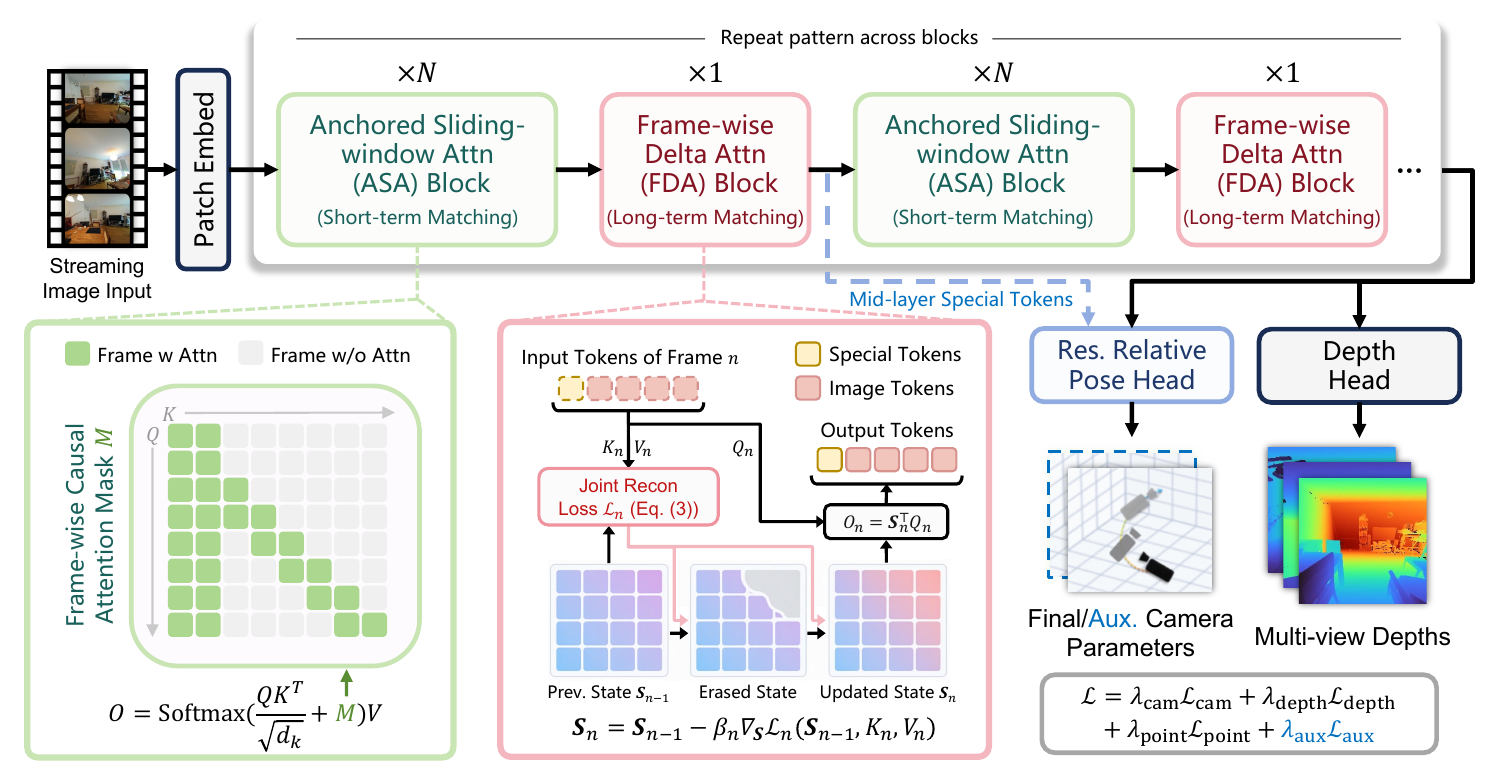}
\caption{Overview of Delta3R. Given an image stream, a ViT encoder embeds each frame, and a hybrid backbone processes the resulting tokens (\textbf{Top}). Anchored Sliding-window Attention (\textbf{Bottom Left}) attends only to prefilled anchor frames ($n_a=2$) and a local window ($n_w=2$), while Frame-wise Delta Attention (\textbf{Bottom Middle}) maintains the long-horizon state $\mathbf{S}_n$ using current-frame keys $K_n$ and values $V_n$ for state updates and queries $Q_n$ for retrieval, following the delta rule below. Finally, depth and relative-pose heads decode the backbone tokens, with auxiliary supervision $\mathcal{L}_{\mathrm{aux}}$ applied to mid-layer special tokens to strengthen representations (\textbf{Bottom Right}).}
\label{fig:method:pipeline}
\end{figure*}
% !TeX root = ../main.tex
% !TEX root = ../main.tex
\section{Related Work}
\label{sec:related_works}

\subsection{3D Reconstruction}
\label{subsec:related_works:3D Reconstruction}
Multi-view 3D reconstruction estimates camera poses and scene geometry. Classical SfM/MVS pipelines \citep{schoenberger2016sfm, Agarwal_Snavely_Simon_Seitz_Szeliski_2009, Snavely_Seitz_Szeliski_2023, pan2024glomap, fastmap2025} require reliable overlap and costly optimization, whereas feed-forward models directly regress geometry: DUSt3R \citep{dust3r_cvpr24} and MASt3R \citep{mast3r_eccv24} operate on image pairs, while VGGT \citep{wang2025vggt, wang2026vggtomega} extends to multiple views. Subsequent work improves reconstruction accuracy \citep{wang2026pi3permutationequivariantvisualgeometry, zhang2025flare, lin2025depth3recoveringvisual}, incorporates geometric priors \citep{keetha2026mapanything, liu2026worldmirror, hyworld2026, team2025hunyuanworld}, or targets scalability \citep{shen2026fastvggt, wang2026blocksparse, liu2025vggtxvggtmeetsdense, shu2026litevggt, wang2026httm, kim2026hess}, view synthesis \citep{jiang2025anysplat, xu2025depthsplat, zhang2026anchorsplat, li2026foresplatoptimizationawareforesightfeedforward}, and dynamic scenes \citep{zhoupage, hu2025vggt4d, Zhang_2026_CVPR, He_2026_CVPR, jiang2026omnix}. Despite these advances, most assume offline settings and struggle to maintain long-horizon consistency and manage computation overhead over extended sequences.

\subsection{Streaming 3D Reconstruction}
\label{subsec:related_works:Streaming 3D Reconstruction}
Streaming 3D reconstruction methods differ primarily in how they retain and consolidate past observations. Classical SLAM systems \citep{mur2015orb, mur2017orb, campos2021orb} maintain explicit maps and recover global consistency through loop closure and bundle adjustment. Recent foundation-model pipelines instead reconstruct feed-forward submaps and align them through global optimization \citep{murai2025mast3r, maggio2026vggt, deng2026vggtlongchunkitloop}. End-to-end alternatives replace explicit maps with learned history: CUT3R \citep{wang2025continuous} updates a persistent recurrent state; causal or windowed transformers process selected temporal context \citep{zhuo2026streaming, stream3r2025, li2026wint3r, Cheng_2026_CVPR, han2026revisitinglocalcontextlonghorizon}; and cache-based methods retain or compress historical KV features \citep{yuan2026infinitevggtvisualgeometrygrounded, su2026xstreamvggtextremelymemoryefficientstreaming,chen2026geometric}. A complementary line consolidates history through inference-time adaptation. TTT3R \citep{Chen2026TTT3R}, LoGeR \citep{zhang2026loger}, Scal3R \citep{Xie_2026_CVPR}, and ZipMap \citep{jin2026zipmap} encode observations into model parameters or compact states, but require online optimization. Closest to our setting, HorizonStream \citep{cheng2026horizonstreamlonghorizonattentionstreaming} augments selected window-attention layers with token-wise KDA \citep{kimiteam2025kimilinearexpressiveefficient} to mitigate scale drift and attention sinks. In contrast, rather than directly applying token-wise recurrence to image streams, we introduce Frame-wise Delta Attention (FDA), which jointly updates a fixed-size memory from all tokens within each frame. And we interleave FDA with anchored sliding-window attention to manage geometric evidence at different temporal ranges and granularities.

\subsection{Linear Attention and the Delta Rule}
\label{subsec:related_works:Linear Attention}
Linear attention represents sequence history with a bounded recurrent state \citep{katharopoulos2020transformers, schlag2021linear}, making it well suited to streaming. Delta-rule variants introduce error-corrective writes: DeltaNet \citep{yang2024parallelizing} enables parallel evaluation via a WY representation, Gated Delta Networks \citep{yang2025gated} add data-dependent decay, and KDA \citep{kimiteam2025kimilinearexpressiveefficient} adds channel-wise retention. ARL2 \citep{li2026arl2} adapts Gated Delta Networks to video by combining intra-frame softmax attention with inter-frame recurrence; however, while tokens share a pre-update state for reading, memory is still written token by token through an existing chunkwise kernel. FDA instead performs a joint weighted update over all tokens in each frame, enabling bidirectional intra-frame interaction and frame-granular acceleration.

% !TeX root = ../main.tex
% !TEX root = ../main.tex
\begin{figure*}[!t]
\centering
\includegraphics[width=\textwidth]{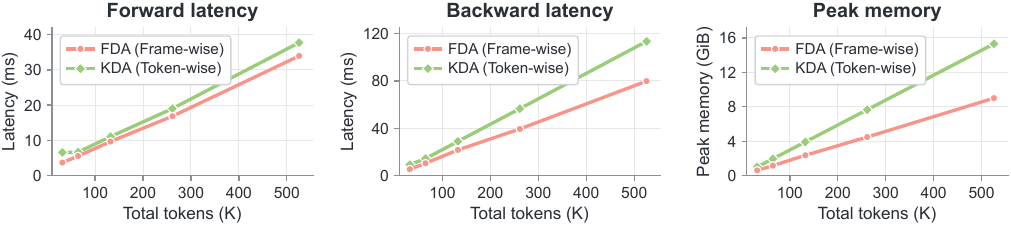}
\caption{Module-level forward/backward latency and peak memory at varying sequence lengths. KDA uses its default chunk size of 64 tokens, following HorizonStream \citep{cheng2026horizonstreamlonghorizonattentionstreaming}, whereas FDA uses 4-frame chunks in this benchmark, as configured in our model. We vary input frames $N$ from 32 to 512, with $P=1024$ tokens per frame.}
\label{fig:method:fda:efficiency}
\end{figure*}

\section{Method}
\label{sec:method}
As illustrated in \cref{fig:method:pipeline}, Delta3R processes an RGB stream $\{I_n\}_{n=1}^{N}$ and predicts per-frame camera parameters $\hat{\mathbf g}_n$, dense depth $\hat D_n$, and per-pixel confidence and validity. Its hybrid backbone factorizes temporal context: \emph{Frame-wise Delta Attention} (FDA) maintains fixed-size recurrent memory for long-range geometry (\cref{subsec:method:fda}), while anchored sliding-window attention (ASA) captures local correspondences (\cref{subsec:method:model}). A depth head decodes image features, and \emph{Residual Relative Pose Head} refines adjacent transforms derived from pretrained absolute predictions. \emph{Intermediate Camera Supervision} (ICS) provides geometric guidance on tokens from intermediate layers, alongside the reconstruction objectives in \cref{subsec:method:loss}.

\subsection{Frame-wise Delta Attention (FDA)}
\label{subsec:method:fda}
\subsubsection{Update Rule}
\label{subsec:method:fda:update rule}
To preserve long-horizon context with fixed-size memory, FDA builds on the recurrent view of linear attention \citep{yang2025gated}, where the hidden state is updated by gradient descent on a loss $\mathcal{L}_t$:
\begin{equation}
\begin{aligned}
\mathbf S_t=\mathbf S_{t-1}-\beta_t\nabla_{\mathbf S}\mathcal L_t(\mathbf S_{t-1}), \quad \mathbf o_t=\mathbf S_t^\top\mathbf q_t.
\end{aligned}
\label{eq:method:rnn}
\end{equation}
where $\mathbf{S}_{t}$ is the hidden state and $\beta_{t}$ is the learning rate. Gated Delta Networks \citep{yang2025gated} use the key--value reconstruction loss $\mathcal{L}_{t} \left( \mathbf{S} \right) =\frac{1}{2} \left\| \mathbf{S}^{\top} \mathbf{k}_{t}-\mathbf{v}_{t} \right\|^{2}$. KDA \citep{kimiteam2025kimilinearexpressiveefficient} further introduces a channel-wise retention factor $\boldsymbol{\alpha}_{t} \in[0,1]^{d_k}$ to decay the previous state before the gradient step, yielding $\mathbf S_t \in\mathbb R^{d_k\times d_v}$:
\begin{equation}
\begin{aligned}
\mathbf S_t=(\mathbf{I}-\beta_t\mathbf k_t\mathbf k_t^\top)\mathrm{Diag}(\boldsymbol{\alpha}_t)\mathbf S_{t-1}+\beta_t\mathbf k_t\mathbf v_t^\top.
\end{aligned}
\label{eq:method:kda update rule}
\end{equation}
KDA updates the state token by token under causal constraints. Streaming 3D reconstruction instead requires causality across frames and bidirectional interactions within each frame. We therefore introduce FDA, which jointly reconstructs all tokens of an incoming frame within a single update:
\begin{equation}
\begin{gathered}
\mathcal L_n(\mathbf S)=\frac{1}{2}\left({\frac{1}{P}\sum_{p=1}^{P}}{\lambda_{n,p}}\left\|\mathbf S^\top\mathbf k_{n,p}-\mathbf v_{n,p}\right\|^2\right),\\
P=P_s+P_h\times P_w.
\end{gathered}
\label{eq:method:fda reconstruction loss}
\end{equation}
where $n$ indexes frames, $P_h \times P_w$ is the spatial feature-map resolution, and $P_s$ is the number of special tokens. The per-token weights ${\lambda_{n,p}}$ allow the model to adaptively prioritize the reconstruction of informative tokens. We absorb the learning rate $\beta_n$ into these weights to define the effective write strength ${\mu_{n,p}}:=\beta_n{\lambda_{n,p}}$. Applying channel-wise retention followed by a gradient step on $\mathcal{L}_n$ then yields:
\begin{equation}
\begin{aligned}
\mathbf S_n&=\left[\mathbf{I}-{\frac{1}{P}\sum_{p=1}^{P}}{\mu_{n,p}}\mathbf k_{n,p}\mathbf k_{n,p}^\top\right]\mathrm{Diag}(\boldsymbol{\alpha}_n)\mathbf S_{n-1}\\
&\quad+{\frac{1}{P}\sum_{p=1}^{P}}{\mu_{n,p}}\mathbf k_{n,p}\mathbf v_{n,p}^\top, \quad
\mathbf o_{n,p}=\mathbf S_n^\top\mathbf q_{n,p}.
\end{aligned}
\label{eq:method:fda update rule}
\end{equation}

\subsubsection{Hardware-Efficient Chunkwise Algorithm}
\label{subsec:method:fda:chunkwise algorithm}

Direct evaluation of \cref{eq:method:fda update rule} requires per-frame updates. We extend WY/UT construction \citep{kimiteam2025kimilinearexpressiveefficient, yang2024parallelizing} to formulate these updates as more efficient chunk-wise matrix operations. Below we present the formulation and interpretation; the derivation is provided in \cref{app:fda-chunkwise}.

\textbf{Chunkwise notation.} For chunk $b$ of $G$ frames, let $\mathbf S_{[b]}:=\mathbf S_{bG}$ denote its entry state and $\boldsymbol{\gamma}_{[b]}^{i\rightarrow j}:=\prod_{l=i}^{j}\boldsymbol{\alpha}_{[b]}^l$ the cumulative retention, with $\boldsymbol{\gamma}_{[b]}^{i\rightarrow j}=\mathbf{1}$ for $i>j$. For $X\in\{K,Q,V,O\}$, let $X_{[b]}^r$ collect the $P$ tokens of frame $r$ and stack the frames as:
\[
\mathcal X_{[b]}:=\big[(X_{[b]}^1)^\top,\ldots,(X_{[b]}^G)^\top\big]^\top.
\]
Broadcasting each cumulative retention over its frame's $P$ tokens gives $\boldsymbol{\Gamma}_{[b]},\boldsymbol{\Gamma}_{[b]}^{\rightarrow G}\in\mathbb R^{{GP}\times d_k}$, which stack $\boldsymbol{\gamma}_{[b]}^{1\rightarrow r}$ and $\boldsymbol{\gamma}_{[b]}^{(r+1)\rightarrow G}$, respectively. We then fold retention into the keys and queries as:
\begin{equation}
\begin{aligned}
\bar{\mathcal K}_{[b]}&:=\boldsymbol{\Gamma}_{[b]}\odot\mathcal K_{[b]},\\
\underline{\mathcal K}_{[b]}&:=\mathcal K_{[b]}\oslash\boldsymbol{\Gamma}_{[b]},\\
\bar{\mathcal Q}_{[b]}&:=\boldsymbol{\Gamma}_{[b]}\odot\mathcal Q_{[b]}.
\end{aligned}
\label{eq:method:fda decay folding}
\end{equation}
where $\odot$ and $\oslash$ denote element-wise multiplication and division, respectively.

\textbf{Write strengths and causal masks.} For each frame $r\in\{1,\ldots,G\}$, collect its token-wise write strengths in ${\mathbf B_{[b]}^r}:=\operatorname{Diag}({\mu_{bG+r,1}},\ldots,{\mu_{bG+r,P}})\in\mathbb R^{{P}\times{P}}$, and let ${\mathcal B_{[b]}}:=\operatorname{BlockDiag}({\mathbf B_{[b]}^1},\ldots,{\mathbf B_{[b]}^G})$. We use frame-causal masks $\mathbf M^-,\mathbf M\in\{0,1\}^{GP\times GP}$: their $(r_{\mathrm{row}},r_{\mathrm{col}})$ block is all ones when $r_{\mathrm{col}}<r_{\mathrm{row}}$ and $r_{\mathrm{col}}\le r_{\mathrm{row}}$, respectively, and zero otherwise.

\textbf{UT transform.} The frame updates can then be packed into:
\begin{equation}
\begin{gathered}
\mathcal T_{[b]}=\Bigl(\mathbf{I}_{{GP}}+{\frac{1}{P}}{\mathcal B_{[b]}}\left[(\bar{\mathcal K}_{[b]}\underline{\mathcal K}_{[b]}^\top)\odot\mathbf M^-\right]\Bigr)^{-1}{\mathcal B_{[b]}},\\[2pt]
\mathcal W_{[b]}=\mathcal T_{[b]}\bar{\mathcal K}_{[b]},\qquad\mathcal U_{[b]}=\mathcal T_{[b]}\mathcal V_{[b]}.
\end{gathered}
\label{eq:method:fda ut representation}
\end{equation}
Because $\mathbf M^-$ is strictly frame-causal, the matrix inside the inverse is unit lower triangular. Its inverse can therefore be computed efficiently through an iterative row-wise approach by forward
substitution in Gaussian elimination \citep{grcar2011mathematicians}. Using this solve, we define the weighted reconstruction residuals $\mathcal E_{[b]}:=\mathcal U_{[b]}-\mathcal W_{[b]}\mathbf S_{[b]}$, from which the chunk-wise update and output follow:
\begin{equation}
\begin{aligned}
\mathbf S_{[b+1]}
&=\operatorname{Diag}(\boldsymbol{\gamma}_{[b]}^{1\rightarrow G})\mathbf S_{[b]}+{\frac{1}{P}}\left[\boldsymbol{\Gamma}_{[b]}^{\rightarrow G}\odot\mathcal K_{[b]}\right]^\top\mathcal E_{[b]},\\[2pt]
\mathcal O_{[b]}
&=\bar{\mathcal Q}_{[b]}\mathbf S_{[b]}\quad+{\frac{1}{P}}\left[(\bar{\mathcal Q}_{[b]}\underline{\mathcal K}_{[b]}^\top)\odot\mathbf M\right]\mathcal E_{[b]}.
\end{aligned}
\label{eq:method:fda chunkwise output}
\end{equation}
The first line decays the incoming memory and adds residual writes propagated to the chunk end. The second combines an inter-chunk read from $\mathbf S_{[b]}$ with frame-causal, intra-chunk reads from $\mathcal E_{[b]}$.

\textbf{Connection to KDA.} The chunkwise formulation in \cref{eq:method:fda chunkwise output} retains KDA's residual-based WY/UT structure (Eqs.~(8)--(9), \citealp{kimiteam2025kimilinearexpressiveefficient}), while replacing rank-one token correction with a weighted rank-$P$ joint correction over all tokens in a frame. Accordingly, the token-causal mask is replaced by a frame-causal mask, enabling bidirectional interactions within each frame while preserving causality across frames.

\subsubsection{Efficiency Analysis}
\label{subsec:method:fda:efficiency}
Frame-wise updates enable more efficient batched updates. For each $G$-frame chunk, FDA groups $G$ joint updates rather than $GP$ token-wise updates using matrix multiplications and a shared triangular solve, with recurrent state transitions required only between chunks. Consequently, FDA materializes fewer intermediate states and outputs during the forward and backward passes, making it particularly suitable for streaming image processing. \cref{fig:method:fda:efficiency} shows module-level latency and VRAM cost under inputs from 32K to 512K tokens. Our Triton implementation achieves $1.11\times$--$1.78\times$ forward and $1.33\times$--$1.69\times$ backward speedups over token-wise KDA, while reducing peak memory by $39.0\%$--$41.4\%$.

\begin{table*}[!t]
  \caption{Reconstruction results on SpatialBench Dense augmented with Oxford Spires (119 scenes). Ours, Direct uses anchor prefill followed by frame-causal processing; VO Mode uses overlapping windows, Sim(3) stitching, and loop closure. LongStream rows denote stream and batch inference; LingBot-Map only reports its stream mode since its VO mode worsens overall performance \citep{peng2026spatialbenchspatialfoundationmodel}. Abot-Recon-loop denotes the loop-closure variant of Abot-Recon. DPVO and Droid-W predict poses only. $\mathrm{ATE}_{\mathrm{norm}}$ is reported as a dimensionless ratio. Best, second-best, and third-best results are shaded in progressively lighter red; second-best results are underlined.}
  \label{tab:experiment:sota}
  \centering
  \normalsize
  \setlength{\tabcolsep}{4pt}
  \begin{tabular*}{\textwidth}{@{\extracolsep{\fill}}lccccccc@{}}
    \toprule
     & & \multicolumn{2}{c} {Pose} & \multicolumn{2}{c} {Depth} & \multicolumn{2}{c} {Point Cloud}\\
    \cmidrule(r){3-4} \cmidrule(r){5-6} \cmidrule(r){7-8} 
    Methods &Type & AUC@30$\uparrow$ & $\mathrm{ATE}_{\mathrm{norm}}\downarrow$ & $\delta_{1.25}$$\uparrow$ & AbsRel$\downarrow$  & F-Score$\uparrow$ & CD$\downarrow$ \\
    \midrule
    DPVO &SLAM &0.1539 &0.3501 &N/A &N/A &N/A &N/A \\
    VGGT-SLAM &SLAM &0.6148 &0.2264 &0.7872 &0.1914 &0.3485 &0.1746 \\
    Droid-W &SLAM &0.1966 &0.2776 &N/A &N/A &N/A &N/A \\
    \midrule
    TTT3R &TTT &0.3169	&0.4388 &0.7147 &0.2379 &0.1741 &0.2860 \\
    Scal3R &TTT &0.4735 &0.2161 &0.6275 &0.2575 &0.4992 &0.1415 \\
    LoGeR &TTT &0.5632	&0.2247	&0.7371	&0.2126	&0.3379	&0.1573 \\
    \midrule
    InfiniteVGGT &ONLINE &0.3947 &0.4928 &0.7291 &0.2093 &0.2508 &0.1976 \\
    Wint3R &ONLINE &0.2036 &0.6092 &0.7366 &0.2542 &0.1112 &0.4660 \\
    LongStream (stream) &ONLINE &0.2154 &0.4504 &0.6597 &0.2953 &0.0838 &0.4368 \\
    LongStream (batch) &ONLINE &0.3065 &0.3842 &0.6556 &0.2849 &0.0833 &0.4091 \\
    LingBot-Map &ONLINE &\thirdbest 0.6368 &\secondbest \underline{0.1807} &\thirdbest 0.8144 &0.1815 &\thirdbest 0.5052 &\best \textbf{0.1207} \\
    HorizonStream &ONLINE &0.4526 &0.2987 &0.7342 &0.2728 &0.2265 &0.2068 \\
    Abot-Recon &ONLINE &0.4517 &0.3386 &0.7850 &0.1812 &0.3992 &0.2126 \\
    Abot-Recon-loop &ONLINE &0.4576 &0.3362 &0.7834 &\thirdbest 0.1680 &0.3832 &0.2116 \\
    \midrule
    Ours, Direct &ONLINE &\secondbest \underline{0.6626} &\thirdbest 0.1826 &\best \textbf{0.9110} &\best \textbf{0.1298} &\best \textbf{0.5510} &\secondbest \underline{0.1248} \\
    Ours, VO Mode &ONLINE &\best \textbf{0.7227} &\best \textbf{0.1196} &\secondbest \underline{0.9027} &\secondbest \underline{0.1317} &\secondbest \underline{0.5180} &\thirdbest 0.1257 \\
    \bottomrule
  \end{tabular*}

\end{table*}

\subsection{Model Architecture}
\label{subsec:method:model}

\textbf{Hybrid Backbone.} Built upon \citep{wang2026vggtomega}, we replace global attention with ASA and register attention with FDA. ASA attends to a recent causal window and the first $s\ll N$ anchor frames, whose bidirectional prefill provides a shared scale reference \citep{chen2026geometric}. Ground-truth annotations are normalized using the scale established by these anchor frames to align training and inference.

\textbf{Neural Parameterization of FDA.} Given token features $\mathbf x_{n,p}\in\mathbb R^d$, we parameterize each of the $H$ heads as follows, omitting head indices:
\begin{equation}
\begin{aligned}
\mathbf h_{n,p}^{q/k/v}&:=\mathrm{Swish}\!\left(\mathrm{ShortConv}\!\left(\mathbf W_{q/k/v}\mathbf x_{n,p}\right)\right),\\
\mathbf q_{n,p},\,\mathbf k_{n,p}&=\mathrm{L2Norm}(\mathbf h_{n,p}^{q/k})\in\mathbb R^{d_k},\\
\mathbf v_{n,p}&=\mathbf h_{n,p}^{v}\in\mathbb R^{d_v},\\
\boldsymbol{\alpha}_n&=f\!\left({\frac{1}{P}\sum_{p=1}^{P}}\mathbf W_\alpha^\uparrow\mathbf W_\alpha^\downarrow\mathbf x_{n,p}\right)\in[0,1]^{d_k},\\
{\mu_{n,p}}&=\mathrm{Sigmoid}(\mathbf W_\mu\mathbf x_{n,p})\in[0,1].
\end{aligned}
\label{eq:method:fda neural parameterization}
\end{equation}
where $d_k,d_v$ are per-head dimensions and $f$ is a KDA-style decay function. We apply ShortConv followed by Swish to the query, key, and value projections \citep{yang2025gated}, and L2-normalize queries and keys for stability \citep{yang2024parallelizing}. The retention factor $\boldsymbol{\alpha}_n$ is produced by frame-averaged low-rank projections. The token-wise sigmoid predictor directly produces the effective write strength ${\mu_{n,p}}$, allowing each token's contribution to the joint frame update to adapt to its content. Concatenating the head outputs gives $\mathbf o_{n,p}^{\mathrm{cat}}:=\operatorname{Concat}_{h=1}^{H}(\mathbf o_{n,p}^{h})\in\mathbb R^{Hd_v}$. To produce the final output, head-wise RMS normalization and a low-rank sigmoid gate precede the output projection $\mathbf W_o\in\mathbb R^{d\times Hd_v}$:
\begin{equation}
\begin{split}
\mathbf y_{n,p}&=\mathbf W_o\Bigl(\mathrm{Sigmoid}(\mathbf W_g^\uparrow\mathbf W_g^\downarrow\mathbf x_{n,p})\\
&\qquad\odot\mathrm{RMSNorm}(\mathbf o_{n,p}^{\mathrm{cat}})\Bigr).
\end{split}
\label{eq:method:fda output}
\end{equation}

\textbf{Residual Relative Pose Head.} Image tokens feed the depth head, while camera and register tokens feed the pretrained absolute camera decoder. We convert its absolute predictions into adjacent relative poses and learn residual corrections, retaining knowledge in the decoder's weights rather than training a replacement relative head. Let $\widetilde{\mathbf T}_n$ be its seed camera-to-world pose and $\overline{\boldsymbol{\Delta}}_n=\widetilde{\mathbf T}_{n-1}^{-1}\widetilde{\mathbf T}_n$ the adjacent transform, with rotation $\overline{\mathbf R}_n$ and translation $\overline{\mathbf t}_n$. A lightweight MLP $f_\theta$ predicts corrections from descriptors $\mathbf d_n$ taken at the decoder's penultimate activations:
\begin{equation}
\begin{aligned}
(\delta\mathbf t_n,\delta\mathbf q_n)&=f_\theta\bigl(\mathbf d_{n-1},\mathbf d_n,\Delta\mathbf d_n,\mathbf d_n\odot\mathbf d_{n-1}\bigr),
\\
\widehat{\mathbf R}_n&=\overline{\mathbf R}_n\,\mathrm{Rot}(\delta\mathbf q_n), \quad\widehat{\mathbf t}_n=\overline{\mathbf t}_n+\delta\mathbf t_n,
\end{aligned}
\label{eq:method:relative correction}
\end{equation}
where $\Delta\mathbf d_n=\mathbf d_n-\mathbf d_{n-1}$ and $\mathrm{Rot}$ maps a normalized quaternion to a rotation matrix. The refined transforms $\widehat{\boldsymbol{\Delta}}_n=(\widehat{\mathbf R}_n,\widehat{\mathbf t}_n)$ compose as:
\begin{equation}
\begin{aligned}
\widehat{\mathbf T}_1=\widetilde{\mathbf T}_1, \quad\widehat{\mathbf T}_n=\widehat{\mathbf T}_{n-1}\widehat{\boldsymbol{\Delta}}_n,\quad n\geq 2.
\end{aligned}
\label{eq:method:relative composition}
\end{equation}
Initializing $f_\theta$ to output zero translation and identity rotation preserves the seed trajectory at initialization, so adaptation begins with pretrained pose predictions rather than an untrained pose mapping. Field-of-view predictions are also retained from the absolute decoder. Both absolute and multi-gap relative supervision are applied to the composed poses (\cref{subsec:method:loss}).

\begin{table*}[!t]
  \caption{Ablation study on SpatialBench Dense. All variants use 12-layer models and the same reduced training protocol; only within-table differences are comparable. ``$-$\,FDA (GCA)'' and ``$-$\,FDA (KDA)'' replace FDA with GCA \citep{chen2026geometric} and token-wise KDA \citep{kimiteam2025kimilinearexpressiveefficient}, respectively. ``$-$ Token Weight $\lambda_{n,p}$'' uses frame-shared write strengths; ``$-$\,Relative Pose'' directly reads poses from the absolute decoder; ``$-$\,Residual Correction'' directly regresses relative poses instead of residuals from decoder features; and ``$-$\,Intermediate Cam Sup.'' removes ICS ($\mathcal{L}_{\mathrm{aux}}$). Best, second-best, and third-best results are shaded in progressively lighter red; second-best results are underlined.}
  \label{tab:experiment:ablation}
  \centering
  \normalsize
  \setlength{\tabcolsep}{4pt}
  \begin{tabular*}{\textwidth}{@{\extracolsep{\fill}}lcccccc@{}}
    \toprule
     & \multicolumn{2}{c} {Pose} & \multicolumn{2}{c} {Depth} & \multicolumn{2}{c} {Point Cloud}\\
    \cmidrule(r){2-3} \cmidrule(r){4-5} \cmidrule(r){6-7} 
    Methods & AUC@30$\uparrow$ & $\mathrm{ATE}_{\mathrm{norm}}\downarrow$ & $\delta_{1.25}\uparrow$ & AbsRel$\downarrow$  & F-Score$\uparrow$ & CD$\downarrow$ \\
    \midrule
    % Full model &0.5700	&\best 4.1296 &\secondbest 0.8138 &\secondbest 0.1709	&0.3041	&0.1491 \\
    Full model &\secondbest \underline{0.4150} &\best \textbf{0.3844} &\best \textbf{0.8558} &\best \textbf{0.1682} &\secondbest \underline{0.2613} &\thirdbest 0.2526 \\
    $-$\,FDA (GCA) &0.3565 &0.4675 &0.8371	&0.1821	& 0.1847	& 0.3801 \\
    $-$\,FDA (KDA) &0.4078 &\thirdbest 0.4026 &\thirdbest 0.8454 &\secondbest \underline{0.1717} &\thirdbest 0.2478 &0.2838 \\
    $-$ Token Weight $\lambda_{n,p}$ &\thirdbest 0.4082 &\secondbest \underline{0.3902} &\secondbest \underline{0.8550} &\thirdbest 0.1732 &0.2459 &0.2869 \\
    % Historical factorized-write ablation (not reported) &0.4026 &11.01 &0.8648 &0.1736 &0.2494 &0.2609 \\
    $-$\ Relative Pose &\best \textbf{0.4249} &0.5021 &0.8410 &0.1743 &\best \textbf{0.2815} &\best \textbf{0.2249} \\
    $-$\ Residual Correction &0.1757 &0.5319 &0.8411 &\thirdbest 0.1732 &0.0727 &0.6569 \\
    $-$\,Intermediate Cam Sup. &0.3944 &0.4042 &0.8407 &0.1825	&0.1969 &\secondbest \underline{0.2502} \\
    \bottomrule
  \end{tabular*}
\end{table*}
\subsection{Training Losses}
\label{subsec:method:loss}

Initialized from the pretrained VGGT-$\Omega$ weights \citep{wang2026vggtomega}, we optimize our model with
\begin{equation}
\begin{split}
\mathcal L&=\lambda_{\mathrm{cam}}\mathcal L_{\mathrm{cam}}+\lambda_{\mathrm{depth}}\mathcal L_{\mathrm{depth}}\\
&\quad+\lambda_{\mathrm{point}}\mathcal L_{\mathrm{point}}+\lambda_{\mathrm{aux}}\mathcal L_{\mathrm{aux}}.
\end{split}
\label{eq:method:loss}
\end{equation}
Camera supervision $\mathcal{L}_{\mathrm{cam}}$ combines robust absolute regression with multi-gap relative constraints following \citet{han2026revisitinglocalcontextlonghorizon}. The depth term combines uncertainty-aware depth and gradient regression \citep{wang2026vggtomega} with depth-to-normal consistency and validity-mask prediction \citep{hyworld2026}; the point term supervises maps unprojected from predicted depths and cameras, augmented by point-gradient matching \citep{knaebel2026surgeimprovedsurfacegeometry}. Formulations and hyperparameters are given in \cref{app:training-losses}.

\textbf{Intermediate Camera Supervision.}
ICS provides direct geometric guidance during feature extraction rather than relying solely on final-output supervision. We reuse the final camera head $h_{\mathrm{cam}}$ to decode intermediate camera and register tokens as $\hat{\mathbf g}_n^{(l)}=h_{\mathrm{cam}}\!\left(z_{n,l}^{\mathrm{cam}},z_{n,l}^{\mathrm{register}}\right)$. Collecting the $N$ frames' predictions into $\mathcal G_l$, we apply
\begin{equation}
\label{eq:method:aux-loss}
\begin{aligned}
\mathcal L_{\mathrm{aux}}&=\mathcal L_{\mathrm{cam\text{-}abs}}\!\left(\mathcal G_l\right)+\mathcal L_{\mathrm{cam\text{-}rel}}\!\left(\mathcal G_l\right).
\end{aligned}
\end{equation}
This loss encourages pose-informative intermediate features. We supervise a single middle layer $l=\lfloor L/2\rfloor$ to provide intermediate geometric guidance while limiting training-memory overhead, as validated in \cref{app:intermediate-camera-supervision}.

% !TeX root = ../main.tex
% !TEX root = ../main.tex

\begin{figure*}[!t]
\centering
\includegraphics[width=\textwidth,height=\textheight,keepaspectratio]{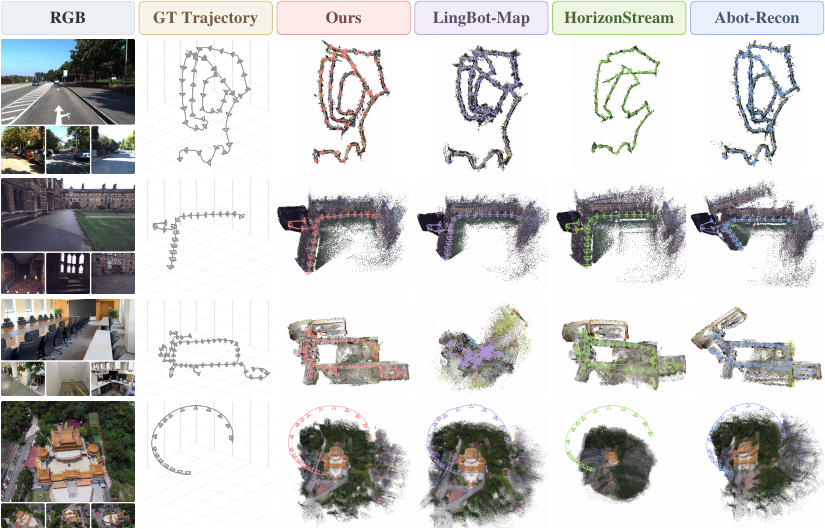}
\caption{Qualitative comparison of reconstructed trajectories and point clouds. Columns from left to right show four representative input RGB frames, GT Trajectory, Delta3R, LingBot-Map, HorizonStream, and Abot-Recon. Rows from top to bottom represent four scenarios: urban driving (KITTI Odometry 02, 1,554 frames), campus walkthrough (Oxford Spires Keble College 03, 320 frames), multi-floor indoor traversal (internal, 1,589 frames), and aerial scenes (internet, 538 frames). Each method uses its most accurate inference mode. Predicted trajectories are Sim(3)-aligned to the GT from dataset or GLOMAP \citep{pan2024glomap}.}
\label{fig:experiment:pointcloud}
\end{figure*}

\section{Experiments}
\label{sec:experiments}

\subsection{Experimental Setup}
\label{subsec:experiments:experimental setup}

\textbf{Benchmark and Metrics.} We evaluate on SpatialBench Dense \citep{peng2026spatialbenchspatialfoundationmodel}, comprising 109 scenes from 15 real-world and synthetic datasets, augmented with ten 320-frame Oxford Spires sequences \citep{tao2025spires} featuring scene transitions, revisits, and scale changes. The benchmark averages approximately 560 frames per scene. Following the evaluation protocol of \citet{peng2026spatialbenchspatialfoundationmodel}, we report relative-pose AUC@30, depth $\delta_{1.25}$ and AbsRel, and TSDF-fused point-cloud F-Score and Chamfer distance (CD). Raw ATE is scale-sensitive, allowing large-scale datasets to dominate the scene average (\cref{app:ate-normalization}). We therefore report $\mathrm{ATE}_{\mathrm{norm}}$, dividing each sequence's Sim(3)-aligned ATE by its ground-truth RMS radius before averaging over valid scenes. Results under the official scene-weighted evaluation protocol on the original SpatialBench datasets, including raw ATE, are provided in \cref{app:spatialbench-official,tab:app:spatialbench-official}.

\textbf{Baselines.} We compare three paradigms: \textit{online inference}---InfiniteVGGT \citep{yuan2026infinitevggtvisualgeometrygrounded}, Wint3R \citep{li2026wint3r}, LongStream \citep{Cheng_2026_CVPR}, LingBot-Map \citep{chen2026geometric}, HorizonStream \citep{cheng2026horizonstreamlonghorizonattentionstreaming}, Abot-Recon \citep{han2026revisitinglocalcontextlonghorizon}; \textit{test-time training}---TTT3R \citep{Chen2026TTT3R}, Scal3R \citep{Xie_2026_CVPR}, and LoGeR \citep{zhang2026loger}; and \textit{SLAM-based methods}---DPVO \citep{teed2023deep}, VGGT-SLAM \citep{maggio2026vggt}, and Droid-W \citep{Li_2026_CVPR}.

\textbf{Implementation.} Delta3R is initialized from the 1B VGGT-$\Omega$ checkpoint \citep{wang2026vggtomega}. FDA replaces register attention at blocks $\{2,6,9,14,20\}$ with a four-frame update chunk, while ASA and the camera head use a 64-frame causal window with 8 anchor frames. Training uses a mixture of 57 data sources: Stage~I adapts the model to causal attention for 50K iterations with up to 48 views, and Stage~II trains for 100K iterations on temporally ordered video with 48--320 views. Please refer to \cref{app:data-mixture,app:training-configuration} for more details.

\textbf{Inference Modes.} \emph{Direct Mode} jointly prefills the first $\min(N,8)$ frames as anchor prefix, then updates a fixed-size ASA KV cache and recurrent FDA state frame by frame. Although history storage remains bounded, accumulated prediction errors can limit its effective inference horizon. For longer streams, \emph{Visual Odometry (VO) Mode} resets state between 64-frame windows with an 8-frame overlap to limit error propagation. Sim(3) alignment over shared frames stitches local maps. We further apply loop closure~\citep{han2026revisitinglocalcontextlonghorizon} to refine trajectories and mitigate scale drift.

\subsection{Comparison with SOTA}
\label{subsec:experiments:comparison}
\textbf{Overall Comparison.} Direct inference outperforms the competing baselines on four of the six aggregate metrics in \cref{tab:experiment:sota} and achieves the best depth accuracy, AbsRel, and F-Score among all listed configurations, including VO Mode. Relative to the strongest competing result for each metric in this table, it improves relative-pose AUC by $4.1\%$, raises depth accuracy by $9.66$ percentage points, reduces AbsRel by $22.7\%$ relative to Abot-Recon-loop, and increases F-Score by $9.1\%$. Global trajectory drift remains a limitation: $\mathrm{ATE}_{\mathrm{norm}}$ is $1.1\%$ higher than LingBot-Map's, the best competing result. \cref{fig:experiment:pointcloud} illustrates accurate reconstruction along looping paths (rows 1 and 3) and an out-and-back path (row 2). The smooth trajectories and consistent geometry across driving, campus, multi-floor indoor, and aerial scenes suggest cross-scenario generalization. Our evaluated configuration also achieves the lowest per-sequence ATE among the displayed methods on all five trajectory examples in \cref{fig:experiment:pose}. Additional depth comparisons and sequence-level trajectory analysis are provided in \cref{app:qualitative}.

\textbf{Inference-mode Trade-off.} VO Mode achieves the best aggregate AUC and $\mathrm{ATE}_{\mathrm{norm}}$ among the methods in \cref{tab:experiment:sota}. Compared with Direct mode, it improves AUC by $9.1\%$ and reduces $\mathrm{ATE}_{\mathrm{norm}}$ by $34.5\%$. Depth $\delta_{1.25}$ decreases by $0.83$ percentage points, AbsRel increases by $1.5\%$, F-Score drops by $6.0\%$, and CD increases slightly by $0.7\%$. Thus, direct mode favors geometry-centric applications, whereas VO Mode favors pose-centric applications.

% \begin{table}[t]
%   \caption{Reconstruction results on Spatial Bench (Medium), comparing LingbotMap with Delta3R under 64-frame windowed and full causal inference.}
%   \label{tab:experiment:sota}
%   \begin{center}
%   \tabcolsep=0.15cm
%   \resizebox{0.99\textwidth}{!}{
%   \begin{tabular}{lcccccc}
%     \toprule
%      & \multicolumn{2}{c} {Pose} & \multicolumn{2}{c} {Depth} & \multicolumn{2}{c} {Point Cloud}\\
%     \cmidrule(r){2-3} \cmidrule(r){4-5} \cmidrule(r){6-7} 
%     Methods & AUC@30$\uparrow$ & ATE$\downarrow$ & $\delta_{1.25}$$\uparrow$ & AbsRel$\downarrow$  & F-Score$\uparrow$ & CD$\downarrow$ \\
%     \midrule
%     LingbotMap (160K iter, 24-320 frames) &0.6578 &\textbf{0.5429} &0.8511  &0.1418 &0.5010 &0.0993  \\
%     Ours (50K, 1-48 frames, 64 window infer) &0.6929 &0.8932 &0.9339	&0.0913 &\textbf{0.6223} &\textbf{0.0842} \\
%     Ours (50K, 1-48 frames, full causal infer) &\textbf{0.7624} &0.7705 &\textbf{0.9347}	&\textbf{0.0909} &0.6206 &0.0848 \\
%     \bottomrule
%   \end{tabular}
% }\end{center}
% \end{table}

\subsection{Ablation Study}
\label{subsec:experiments:ablation study}

\textbf{Protocol.} All ablations use the same reduced 12-layer model and training setup; each run changes only the component under study. Therefore, only within-table differences are meaningful, and the results are not directly comparable to \cref{tab:experiment:sota}. Full details are provided in \cref{app:training-configuration}.

\textbf{Memory Mechanism.} Replacing FDA with GCA reduces AUC and F-Score by $14.1\%$ and $29.3\%$, showing the advantage of FDA's learned memory updates in this setting. Token-wise KDA narrows the gap but remains $1.7\%$ lower in AUC and $5.2\%$ lower in F-Score, supporting the joint frame-wise update.

\textbf{Token-wise Write Strengths.} Replacing token-wise $\mu_{n,p}$ with frame-shared $\beta_n$ (\cref{subsec:method:fda:update rule}) reduces AUC and F-Score by $1.6\%$ and $5.9\%$, supporting content-adaptive write strengths. Complementary analysis of the trained full model (\cref{app:write-strengths}) shows that camera and register tokens consistently receive higher average per-token write strengths than patch tokens, aligning with their critical role in pose decoding.

\textbf{Pose Decoding and Supervision.} Directly tuning the pretrained absolute decoder for pose prediction raises $\mathrm{ATE}_{\mathrm{norm}}$ from $0.3844$ to $0.5021$ ($30.6\%$). Despite modest gains in AUC, F-Score, and CD, significantly worse trajectory alignment suggests its limited generalization to sequences much longer than those used in training. Direct relative pose regression (``$-$\,Residual Correction'') also markedly degrades performance, suggesting that residual refinement of seed relative poses is an easier learning target. Removing ICS degrades pose and depth accuracy and reduces F-Score by $24.6\%$, supporting benefits of intermediate geometric guidance for overall reconstruction quality.

% !TeX root = ../main.tex
% !TEX root = ../main.tex
\section{Conclusion}
\label{sec:conclusion}

Delta3R demonstrates that high-quality streaming reconstruction is compatible with bounded history storage when persistent context and local correspondence are handled appropriately. Ablations support frame-wise, content-adaptive memory updates and intermediate geometric supervision, while identifying global trajectory accuracy as the principal benefit of residual relative decoding. These findings emphasize that effective streaming reconstruction depends on both how history is retained and how geometric cues are learned. Nevertheless, resource scalability does not ensure long-horizon consistency: drift persists, and the VO pipeline helps improve aggregate pose accuracy but lowers depth accuracy and point-cloud quality. A key next step is therefore to suppress long-horizon drift while preserving the cross-window context needed for coherent reconstruction.
\clearpage
\section*{LLM Usage Statement}
CodeBuddy was used to assist with language polishing and editing, drafting selected passages, mathematical derivations, and figure layout. All AI-assisted content is reviewed, verified, and revised as needed by the authors, who take full responsibility for the accuracy, originality, and integrity of the final submission.

{
    \small
    \bibliographystyle{ieeenat_fullname}
    \bibliography{iclr2027_conference}
}

% Split the supplementary pages from the main-paper PDF before submission.
\clearpage
\appendix
\maketitlesupplementary
% !TeX root = ../main.tex
\begingroup
\raggedbottom
\renewcommand{\topfraction}{0.95}
\renewcommand{\bottomfraction}{0.85}
\renewcommand{\textfraction}{0.05}
\renewcommand{\dbltopfraction}{0.95}
\setlength{\floatsep}{8pt plus 2pt minus 2pt}
\setlength{\textfloatsep}{10pt plus 2pt minus 2pt}
\setlength{\intextsep}{8pt plus 2pt minus 2pt}
\setlength{\dblfloatsep}{8pt plus 2pt minus 2pt}
\setlength{\dbltextfloatsep}{10pt plus 2pt minus 2pt}

\section{Appendix}

This supplement provides the FDA derivation (\cref{app:fda-chunkwise}), additional evaluation and analysis (\cref{app:ate-normalization,app:write-strengths,app:inference-efficiency,app:spatialbench-official,app:intermediate-camera-supervision,app:qualitative}), and training details (\cref{app:data-mixture,app:training-configuration,app:training-losses}).

\subsection{Derivation of the FDA Chunkwise Algorithm}
\label{app:fda-chunkwise}
\begingroup
\allowdisplaybreaks[1]

We derive the UT transform and chunkwise outputs in \cref{eq:method:fda ut representation,eq:method:fda chunkwise output} from the frame-wise update in \cref{eq:method:fda update rule}, following the WY/UT derivation of KDA \citep{kimiteam2025kimilinearexpressiveefficient} (Appendix~B).

\textbf{Notation and frame-wise recurrence.}
Consider an attention head and a chunk $b\ge 0$ of $G$ frames. For frame index $r\in\{1,\ldots,G\}$ within the chunk, let $X_{[b]}^r:=X_{bG+r}$ collect the $P=P_s+P_hP_w$ token rows of frame $bG+r$, where $K_{[b]}^r,Q_{[b]}^r\in\mathbb R^{P\times d_k}$ and $V_{[b]}^r,O_{[b]}^r\in\mathbb R^{P\times d_v}$. Denote the memory state by $\mathbf S_{[b]}^r:=\mathbf S_{bG+r}\in\mathbb R^{d_k\times d_v}$ with chunk-entry state $\mathbf S_{[b]}^0:=\mathbf S_{[b]}=\mathbf S_{bG}$, the channel-wise retention by $\boldsymbol{\alpha}_{[b]}^r:=\boldsymbol{\alpha}_{bG+r}\in[0,1]^{d_k}$, and the diagonal write-strength matrix by
\[
\mathbf B_{[b]}^r:=\operatorname{Diag}(\mu_{bG+r,1},\ldots,\mu_{bG+r,P})\in\mathbb R^{P\times P}.
\]
Defining the single-frame transition matrix $\mathbf A_{[b]}^r\in\mathbb R^{d_k\times d_k}$ as
\begin{equation}
\mathbf A_{[b]}^r:=\Bigl(\mathbf{I}_{d_k}-\frac{1}{P}(K_{[b]}^r)^\top\mathbf B_{[b]}^r K_{[b]}^r\Bigr)\operatorname{Diag}(\boldsymbol{\alpha}_{[b]}^r),
\label{eq:method:fda chunk transition}
\end{equation}
the token-summed update in \cref{eq:method:fda update rule} and per-frame readout take the compact matrix recurrence form
\begin{equation}
\begin{split}
\mathbf S_{[b]}^r&=\mathbf A_{[b]}^r\mathbf S_{[b]}^{r-1}+\frac{1}{P}(K_{[b]}^r)^\top\mathbf B_{[b]}^r V_{[b]}^r,\\
O_{[b]}^r&=Q_{[b]}^r\mathbf S_{[b]}^r.
\end{split}
\label{eq:app:fda affine recurrence}
\end{equation}
Unrolling \cref{eq:app:fda affine recurrence} from $\mathbf S_{[b]}^0$ to frame $r$ yields
\begin{equation}
\begin{aligned}
\mathbf S_{[b]}^r
&=\underbrace{\Biggl(\prod_{i=1}^{r}\mathbf A_{[b]}^i\Biggr)}_{:=\mathbf P_{[b]}^r}\mathbf S_{[b]}^0\\
&\quad+\underbrace{\frac{1}{P}\sum_{i=1}^{r}\Biggl(\prod_{j=i+1}^{r}\mathbf A_{[b]}^j\Biggr)(K_{[b]}^i)^\top\mathbf B_{[b]}^i V_{[b]}^i}_{:=\mathbf H_{[b]}^r}\\
&=\mathbf P_{[b]}^r\mathbf S_{[b]}^0+\mathbf H_{[b]}^r,
\end{aligned}
\label{eq:method:fda partial expansion}
\end{equation}
where matrix products expand with decreasing frame indices from left to right (i.e., $\prod_{i=1}^{r}\mathbf A_{[b]}^i=\mathbf A_{[b]}^r\cdots\mathbf A_{[b]}^1$), and empty products equal $\mathbf I_{d_k}$. Our goal is to transform $\mathbf P_{[b]}^r\in\mathbb R^{d_k\times d_k}$ and $\mathbf H_{[b]}^r\in\mathbb R^{d_k\times d_v}$ into matrix forms suitable for chunkwise parallel computation. Define the cumulative retention
\[
\boldsymbol{\gamma}_{[b]}^{i\rightarrow j}:=\prod_{l=i}^{j}\boldsymbol{\alpha}_{[b]}^l\in\mathbb R^{d_k}
\]
for $i\le j$ (with $\boldsymbol{\gamma}_{[b]}^{i\rightarrow j}:=\mathbf{1}_{d_k}$ for $i>j$), and abbreviate $\boldsymbol{\gamma}_{[b]}^r:=\boldsymbol{\gamma}_{[b]}^{1\rightarrow r}$.

We first show that $\mathbf P_{[b]}^r$, a product of generalized Householder-like rank-$P$ updates, admits a compact WY representation \citep{bischof1987wy}.

\begin{proposition}
\label{prop:app:fda_P_wy}
The transition matrix $\mathbf P_{[b]}^r$ can be expressed as
\begin{equation}
\begin{split}
\mathbf P_{[b]}^r&=\operatorname{Diag}(\boldsymbol{\gamma}_{[b]}^r)\\
&\,-\frac{1}{P}\sum_{i=1}^{r}\operatorname{Diag}(\boldsymbol{\gamma}_{[b]}^{(i+1)\rightarrow r})(K_{[b]}^i)^\top W_{[b]}^i,
\end{split}
\label{eq:method:fda compact transition}
\end{equation}
where the auxiliary matrix $W_{[b]}^r\in\mathbb R^{P\times d_k}$ satisfies the recurrence relation
\begin{equation}
\begin{split}
W_{[b]}^r&=\mathbf B_{[b]}^r\Biggl(K_{[b]}^r\operatorname{Diag}(\boldsymbol{\gamma}_{[b]}^r)\\
&\,-\frac{1}{P}\sum_{i=1}^{r-1}K_{[b]}^r\operatorname{Diag}(\boldsymbol{\gamma}_{[b]}^{(i+1)\rightarrow r})(K_{[b]}^i)^\top W_{[b]}^i\Biggr).
\end{split}
\label{eq:app:fda w recursion}
\end{equation}
\end{proposition}

\begin{proof}
We proceed by mathematical induction on $r$. For $r=1$, the empty sum in \cref{eq:app:fda w recursion} vanishes, giving $W_{[b]}^1=\mathbf B_{[b]}^1 K_{[b]}^1\operatorname{Diag}(\boldsymbol{\alpha}_{[b]}^1)$, which matches $\mathbf P_{[b]}^1=\mathbf A_{[b]}^1$ in \cref{eq:method:fda chunk transition} since $\boldsymbol{\gamma}_{[b]}^{2\rightarrow 1}=\mathbf{1}_{d_k}$.

\textbf{Inductive step.} Assume \cref{eq:method:fda compact transition} holds for $r-1$. Using
\[
\operatorname{Diag}(\boldsymbol{\alpha}_{[b]}^r)\operatorname{Diag}(\boldsymbol{\gamma}_{[b]}^{j\rightarrow r-1})=\operatorname{Diag}(\boldsymbol{\gamma}_{[b]}^{j\rightarrow r}),
\]
we have
\begin{align*}
\mathbf P_{[b]}^r
&=\Bigl(\mathbf{I}_{d_k}-\frac{1}{P}(K_{[b]}^r)^\top\mathbf B_{[b]}^r K_{[b]}^r\Bigr)\operatorname{Diag}(\boldsymbol{\alpha}_{[b]}^r)\mathbf P_{[b]}^{r-1}\\
&=\Bigl(\mathbf{I}_{d_k}-\frac{1}{P}(K_{[b]}^r)^\top\mathbf B_{[b]}^r K_{[b]}^r\Bigr)\\*
&\quad\cdot\Biggl(\operatorname{Diag}(\boldsymbol{\gamma}_{[b]}^r)\\*
&\qquad-\frac{1}{P}\sum_{i=1}^{r-1}\operatorname{Diag}(\boldsymbol{\gamma}_{[b]}^{(i+1)\rightarrow r})(K_{[b]}^i)^\top W_{[b]}^i\Biggr)\\
&=\operatorname{Diag}(\boldsymbol{\gamma}_{[b]}^r)-\frac{1}{P}\sum_{i=1}^{r-1}\operatorname{Diag}(\boldsymbol{\gamma}_{[b]}^{(i+1)\rightarrow r})(K_{[b]}^i)^\top W_{[b]}^i\\*
&\quad-\frac{1}{P}(K_{[b]}^r)^\top\mathbf B_{[b]}^r K_{[b]}^r\operatorname{Diag}(\boldsymbol{\gamma}_{[b]}^r)\\*
&\quad+\frac{1}{P^2}(K_{[b]}^r)^\top\mathbf B_{[b]}^r K_{[b]}^r\\*
&\qquad\cdot\sum_{i=1}^{r-1}\operatorname{Diag}(\boldsymbol{\gamma}_{[b]}^{(i+1)\rightarrow r})(K_{[b]}^i)^\top W_{[b]}^i\\
&=\operatorname{Diag}(\boldsymbol{\gamma}_{[b]}^r)-\frac{1}{P}\sum_{i=1}^{r-1}\operatorname{Diag}(\boldsymbol{\gamma}_{[b]}^{(i+1)\rightarrow r})(K_{[b]}^i)^\top W_{[b]}^i\\*
&\quad-\frac{1}{P}(K_{[b]}^r)^\top\mathbf B_{[b]}^r\Biggl(K_{[b]}^r\operatorname{Diag}(\boldsymbol{\gamma}_{[b]}^r)\\*
&\qquad-\frac{1}{P}\sum_{i=1}^{r-1}K_{[b]}^r\operatorname{Diag}(\boldsymbol{\gamma}_{[b]}^{(i+1)\rightarrow r})(K_{[b]}^i)^\top W_{[b]}^i\Biggr)\\
&=\operatorname{Diag}(\boldsymbol{\gamma}_{[b]}^r)-\frac{1}{P}\sum_{i=1}^{r-1}\operatorname{Diag}(\boldsymbol{\gamma}_{[b]}^{(i+1)\rightarrow r})(K_{[b]}^i)^\top W_{[b]}^i\\*
&\quad-\frac{1}{P}(K_{[b]}^r)^\top W_{[b]}^r\\
&=\operatorname{Diag}(\boldsymbol{\gamma}_{[b]}^r)-\frac{1}{P}\sum_{i=1}^{r}\operatorname{Diag}(\boldsymbol{\gamma}_{[b]}^{(i+1)\rightarrow r})(K_{[b]}^i)^\top W_{[b]}^i,
\end{align*}
where the last two steps substitute \cref{eq:app:fda w recursion} for $W_{[b]}^r$ and use $\operatorname{Diag}(\boldsymbol{\gamma}_{[b]}^{(r+1)\rightarrow r})=\mathbf{I}_{d_k}$. The inductive step holds.
\end{proof}

Similarly, $\mathbf H_{[b]}^r$ can be expressed in an analogous parallelizable form.

\begin{proposition}
\label{prop:app:fda_H_wy}
The write accumulator $\mathbf H_{[b]}^r$ can be expressed as
\begin{equation}
\mathbf H_{[b]}^r=\frac{1}{P}\sum_{i=1}^{r}\operatorname{Diag}(\boldsymbol{\gamma}_{[b]}^{(i+1)\rightarrow r})(K_{[b]}^i)^\top U_{[b]}^i,
\label{eq:app:fda H wy}
\end{equation}
where the auxiliary matrix $U_{[b]}^r\in\mathbb R^{P\times d_v}$ satisfies the recurrence relation
\begin{equation}
\begin{split}
U_{[b]}^r&=\mathbf B_{[b]}^r\Biggl(V_{[b]}^r\\
&\,-\frac{1}{P}\sum_{i=1}^{r-1}K_{[b]}^r\operatorname{Diag}(\boldsymbol{\gamma}_{[b]}^{(i+1)\rightarrow r})(K_{[b]}^i)^\top U_{[b]}^i\Biggr).
\end{split}
\label{eq:method:fda auxiliary recurrence}
\end{equation}
\end{proposition}

\begin{proof}
We again use mathematical induction on $r$. For $r=1$, \cref{eq:method:fda auxiliary recurrence} gives $U_{[b]}^1=\mathbf B_{[b]}^1 V_{[b]}^1$, matching $\mathbf H_{[b]}^1=\frac{1}{P}(K_{[b]}^1)^\top\mathbf B_{[b]}^1 V_{[b]}^1$.

\textbf{Inductive step.} Assume \cref{eq:app:fda H wy} holds for $r-1$. Then
\begin{align*}
\mathbf H_{[b]}^r
&=\Bigl(\mathbf{I}_{d_k}-\frac{1}{P}(K_{[b]}^r)^\top\mathbf B_{[b]}^r K_{[b]}^r\Bigr)\operatorname{Diag}(\boldsymbol{\alpha}_{[b]}^r)\mathbf H_{[b]}^{r-1}\\*
&\quad+\frac{1}{P}(K_{[b]}^r)^\top\mathbf B_{[b]}^r V_{[b]}^r\\
&=\Bigl(\mathbf{I}_{d_k}-\frac{1}{P}(K_{[b]}^r)^\top\mathbf B_{[b]}^r K_{[b]}^r\Bigr)\\*
&\quad\cdot\Biggl(\frac{1}{P}\sum_{i=1}^{r-1}\operatorname{Diag}(\boldsymbol{\gamma}_{[b]}^{(i+1)\rightarrow r})(K_{[b]}^i)^\top U_{[b]}^i\Biggr)\\*
&\quad+\frac{1}{P}(K_{[b]}^r)^\top\mathbf B_{[b]}^r V_{[b]}^r\\
&=\frac{1}{P}\sum_{i=1}^{r-1}\operatorname{Diag}(\boldsymbol{\gamma}_{[b]}^{(i+1)\rightarrow r})(K_{[b]}^i)^\top U_{[b]}^i\\*
&\quad+\frac{1}{P}(K_{[b]}^r)^\top\mathbf B_{[b]}^r V_{[b]}^r-\frac{1}{P^2}(K_{[b]}^r)^\top\mathbf B_{[b]}^r K_{[b]}^r\\*
&\qquad\cdot\sum_{i=1}^{r-1}\operatorname{Diag}(\boldsymbol{\gamma}_{[b]}^{(i+1)\rightarrow r})(K_{[b]}^i)^\top U_{[b]}^i\\
&=\frac{1}{P}\sum_{i=1}^{r-1}\operatorname{Diag}(\boldsymbol{\gamma}_{[b]}^{(i+1)\rightarrow r})(K_{[b]}^i)^\top U_{[b]}^i\\*
&\quad+\frac{1}{P}(K_{[b]}^r)^\top\mathbf B_{[b]}^r\Biggl(V_{[b]}^r\\*
&\qquad-\frac{1}{P}\sum_{i=1}^{r-1}K_{[b]}^r\operatorname{Diag}(\boldsymbol{\gamma}_{[b]}^{(i+1)\rightarrow r})(K_{[b]}^i)^\top U_{[b]}^i\Biggr)\\
&=\frac{1}{P}\sum_{i=1}^{r-1}\operatorname{Diag}(\boldsymbol{\gamma}_{[b]}^{(i+1)\rightarrow r})(K_{[b]}^i)^\top U_{[b]}^i\\*
&\quad+\frac{1}{P}(K_{[b]}^r)^\top U_{[b]}^r\\
&=\frac{1}{P}\sum_{i=1}^{r}\operatorname{Diag}(\boldsymbol{\gamma}_{[b]}^{(i+1)\rightarrow r})(K_{[b]}^i)^\top U_{[b]}^i,
\end{align*}
where we substituted \cref{eq:method:fda auxiliary recurrence} for $U_{[b]}^r$. The inductive step holds.
\end{proof}

\textbf{UT transform and chunkwise parallel form.}
To pack the recurrences in \cref{eq:app:fda w recursion,eq:method:fda auxiliary recurrence} across all $G$ frames of chunk $b$, stack $X_{[b]}^1,\ldots,X_{[b]}^G$ vertically into $\mathcal X_{[b]}\in\mathbb R^{GP\times d}$ for $X\in\{K,Q,V,O,W,U,E\}$, where $E_{[b]}^r:=U_{[b]}^r-W_{[b]}^r\mathbf S_{[b]}\in\mathbb R^{P\times d_v}$ denotes the per-frame weighted residual (so $\mathcal E_{[b]}=\mathcal U_{[b]}-\mathcal W_{[b]}\mathbf S_{[b]}$). Let $\mathcal B_{[b]}:=\operatorname{BlockDiag}(\mathbf B_{[b]}^1,\ldots,\mathbf B_{[b]}^G)\in\mathbb R^{GP\times GP}$, and define the strict and inclusive frame-causal masks
\begin{equation}
\begin{aligned}
\mathbf M^-&:=\operatorname{StrictTril}(\mathbf{1}_{G\times G})\otimes\mathbf{1}_{P\times P},\\
\mathbf M&:=\operatorname{Tril}(\mathbf{1}_{G\times G})\otimes\mathbf{1}_{P\times P}.
\end{aligned}
\label{eq:method:fda frame masks}
\end{equation}
From \cref{eq:method:fda decay folding}, the $r$-th frame blocks of the retention-folded tensors $\bar{\mathcal K}_{[b]},\underline{\mathcal K}_{[b]},\bar{\mathcal Q}_{[b]}\in\mathbb R^{GP\times d_k}$ are
\[
\begin{aligned}
\bar K_{[b]}^r&=K_{[b]}^r\operatorname{Diag}(\boldsymbol{\gamma}_{[b]}^r),\\
\underline K_{[b]}^r&=K_{[b]}^r\operatorname{Diag}(\boldsymbol{\gamma}_{[b]}^r)^{-1},\\
\bar Q_{[b]}^r&=Q_{[b]}^r\operatorname{Diag}(\boldsymbol{\gamma}_{[b]}^r).
\end{aligned}
\]
Because
\[
\operatorname{Diag}(\boldsymbol{\gamma}_{[b]}^r)\operatorname{Diag}(\boldsymbol{\gamma}_{[b]}^i)^{-1}=\operatorname{Diag}(\boldsymbol{\gamma}_{[b]}^{(i+1)\rightarrow r})
\]
for $i\le r$, the $(r,i)$ frame block of $\bar{\mathcal K}_{[b]}\underline{\mathcal K}_{[b]}^\top$ equals $K_{[b]}^r\operatorname{Diag}(\boldsymbol{\gamma}_{[b]}^{(i+1)\rightarrow r})(K_{[b]}^i)^\top$. Moving the $i<r$ sums in \cref{eq:app:fda w recursion,eq:method:fda auxiliary recurrence} to the left-hand side and stacking over $r=1,\ldots,G$ gives
\begin{equation}
\begin{split}
&\Bigl(\mathbf{I}_{GP}+\frac{1}{P}\mathcal B_{[b]}\bigl[(\bar{\mathcal K}_{[b]}\underline{\mathcal K}_{[b]}^\top)\odot\mathbf M^-\bigr]\Bigr)\\
&\,\cdot\bigl[\mathcal W_{[b]}\;\mathcal U_{[b]}\bigr]
=\mathcal B_{[b]}\bigl[\bar{\mathcal K}_{[b]}\;\mathcal V_{[b]}\bigr].
\end{split}
\label{eq:app:fda triangular system}
\end{equation}
Since $\mathbf M^-$ zeroes out the diagonal and upper-triangular $P\times P$ blocks, the coefficient matrix on the left-hand side is unit lower triangular and always invertible. Multiplying by its inverse yields the UT transform $\mathcal T_{[b]}$ and $\mathcal W_{[b]},\mathcal U_{[b]}$ in \cref{eq:method:fda ut representation}.

Finally, substituting \cref{eq:method:fda compact transition,eq:app:fda H wy} into $\mathbf S_{[b]}^r=\mathbf P_{[b]}^r\mathbf S_{[b]}+\mathbf H_{[b]}^r$ expresses the state at frame $r$ via $E_{[b]}^i=U_{[b]}^i-W_{[b]}^i\mathbf S_{[b]}$:
\begin{equation}
\begin{aligned}
\mathbf S_{[b]}^r
&=\operatorname{Diag}(\boldsymbol{\gamma}_{[b]}^r)\mathbf S_{[b]}\\
&\quad+\frac{1}{P}\sum_{i=1}^{r}\operatorname{Diag}(\boldsymbol{\gamma}_{[b]}^{(i+1)\rightarrow r})(K_{[b]}^i)^\top E_{[b]}^i.
\end{aligned}
\label{eq:method:fda intermediate state}
\end{equation}
Evaluating \cref{eq:method:fda intermediate state} at $r=G$ with $\boldsymbol{\Gamma}_{[b]}^{\rightarrow G}\in\mathbb R^{GP\times d_k}$ stacking $\boldsymbol{\gamma}_{[b]}^{(i+1)\rightarrow G}$ across the $P$ rows of each frame $i$ gives the chunk-exit state $\mathbf S_{[b+1]}=\mathbf S_{[b]}^G$ in \cref{eq:method:fda chunkwise output}. Multiplying \cref{eq:method:fda intermediate state} on the left by $Q_{[b]}^r$ gives the frame output
\begin{equation}
O_{[b]}^r=\bar Q_{[b]}^r\mathbf S_{[b]}+\frac{1}{P}\sum_{i=1}^{r}\bar Q_{[b]}^r(\underline K_{[b]}^i)^\top E_{[b]}^i,
\label{eq:app:fda recovered frame output}
\end{equation}
which stacks across $r=1,\ldots,G$ with mask $\mathbf M$ into $\mathcal O_{[b]}$ in \cref{eq:method:fda chunkwise output}. (When any entry of $\boldsymbol{\gamma}_{[b]}^i$ approaches zero, the masked blocks $(\bar{\mathcal K}_{[b]}\underline{\mathcal K}_{[b]}^\top)\odot\mathbf M^-$ and $(\bar{\mathcal Q}_{[b]}\underline{\mathcal K}_{[b]}^\top)\odot\mathbf M$ are evaluated directly using the division-free products $\boldsymbol{\gamma}_{[b]}^{(i+1)\rightarrow r}$.)
\endgroup

\subsection{Radius-normalized ATE}
\label{app:ate-normalization}

\begin{figure}[!t]
\centering
\includegraphics[width=\columnwidth]{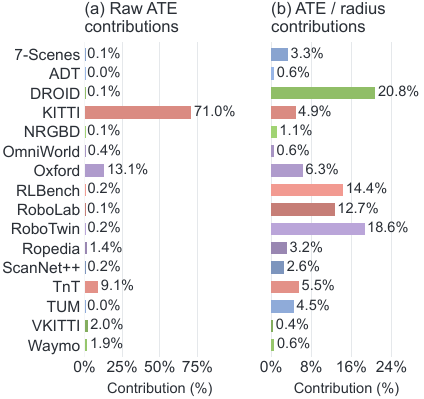}
\caption{Dataset contributions to LingBot-Map's trajectory error across 119 scenes: (a) raw ATE; (b) radius-normalized ATE. Colors identify datasets consistently across panels. The contribution axes in (a) and (b) span different ranges. KITTI, TnT, and Oxford abbreviate KITTI Odometry, Tanks \& Temples, and Oxford Spires.}
\label{fig:app:ate-distribution}
\label{fig:app:ate-values}
\end{figure}

Although Sim(3) alignment resolves the scale ambiguity between predicted and GT trajectories, ATE still depends on the scale of the GT coordinates. On our 119-scene benchmark, KITTI Odometry, Tanks \& Temples, and Oxford Spires account for only 25 scenes ($21.01\%$) but contribute $93.19\%$ of the aggregate raw ATE for LingBot-Map, obscuring errors on robotic and indoor datasets (\cref{fig:app:ate-distribution}a). To reduce this scale dependence, we normalize each sequence's ATE by the root-mean-square (RMS) radius of its GT trajectory.

For sequence $s$, let $\mathbf p_{s,i}\in\mathbb R^3$ denote the GT camera center at evaluation frame $i$, and let $N_s$ denote the number of evaluation frames. We define
\begin{equation}
\begin{gathered}
\bar{\mathbf p}_s=\frac{1}{N_s}\sum_{i=1}^{N_s}\mathbf p_{s,i},\\
R_s=\sqrt{\frac{1}{N_s}\sum_{i=1}^{N_s}\|\mathbf p_{s,i}-\bar{\mathbf p}_s\|_2^2},\\
\mathrm{ATE}_{\mathrm{norm},s}=\mathrm{ATE}_s/R_s,
\end{gathered}
\label{eq:app:ate-normalization}
\end{equation}
where $\mathrm{ATE}_s$ is the translational RMSE after Sim(3) alignment, and $R_s$ measures the spatial extent of the GT trajectory. For the same LingBot-Map predictions, the three datasets' combined share of aggregate error decreases to $16.72\%$ after normalization (\cref{fig:app:ate-distribution}b), considerably reducing scale-driven imbalance in cross-domain comparisons.

Near-static trajectories, however, can yield large normalized errors because $R_s$ is small. In our SpatialBench Dense evaluation, only one scene has limited camera motion. This scene contributes less than $3\%$ of the aggregate normalized ATE and remains included in the evaluation.

\subsection{Distribution of Learned Token Write Strengths}
\label{app:write-strengths}

\begin{figure}[!t]
\centering
\includegraphics[width=\columnwidth]{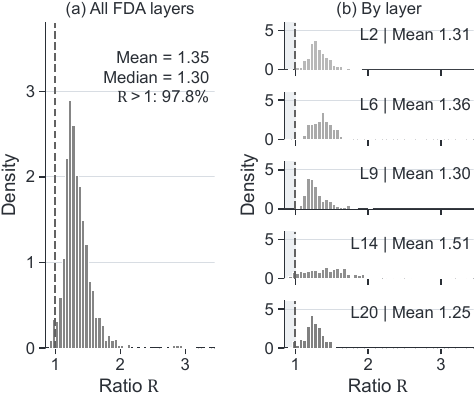}
\caption{Distribution of special-to-patch write-strength ratios $R$, with one ratio per dataset--layer--head combination. Within each combination, write strengths are averaged over frames and tokens in each token group. (a)~Ratios pooled across FDA layers; the dashed line marks equal average write strength ($R=1$). (b)~Per-layer distributions across datasets and heads.}
\label{fig:app:write-strengths}
\end{figure}

To examine the learned token-wise write strengths (\cref{subsec:method:fda:update rule}), we evaluate the trained full model on SpatialBench Dense \citep{peng2026spatialbenchspatialfoundationmodel}. For each dataset, FDA layer, and attention head, we separately average $\mu_{n,p}$ over frames and tokens within two groups: special tokens (camera and register tokens) and patch tokens. The special-to-patch ratio $R$ is the former mean divided by the latter, yielding one ratio per dataset--layer--head combination. \cref{fig:app:write-strengths} summarizes these ratios across the five FDA layers (blocks $\{2,6,9,14,20\}$; \cref{app:training-configuration}).

Special tokens receive higher average per-token write strengths across all five layers: $97.8\%$ of $R$ exceed $1$, with an overall mean of $1.35$ and a median of $1.30$. The strength of this preference varies across layers, with layer~14 showing the strongest average preference and layer~20 the weakest. Together, these results suggest that, without explicit supervision on $\mu_{n,p}$, the model learns a layer-dependent preference for camera and register tokens, consistent with their role in pose decoding.

\subsection{Memory and Runtime Analysis}
\label{app:inference-efficiency}

\begin{figure}[!t]
\centering
\includegraphics[width=\columnwidth]{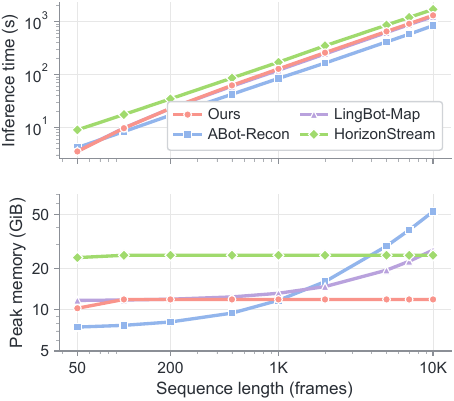}
\caption{Inference time (top) and peak allocated GPU memory (bottom) versus sequence length for each method's direct inference mode. Sequences of up to 10K frames are constructed by repeatedly traversing a 1,800-frame sequence from SpatialBench Dense in alternating directions.}
\label{fig:app:inference-efficiency}
\end{figure}

To assess runtime and memory scalability, we benchmark Delta3R and three baselines in their respective direct inference modes, using the baselines' official implementations and released checkpoints. As shown in \cref{fig:app:inference-efficiency}, Delta3R's inference time grows approximately linearly with sequence length and remains close to that of LingBot-Map on long sequences.

The main advantage is bounded GPU memory usage: Delta3R's peak allocated GPU memory remains at $11.91$\,GiB from 100 to 10K frames. At 10K frames, HorizonStream requires $25.11$\,GiB, while LingBot-Map and Abot-Recon require $27.41$\,GiB and $52.54$\,GiB, respectively. Together, these results show that Delta3R combines approximately linear runtime scaling with a constant GPU memory footprint in direct inference, requiring less than half the peak memory of any tested baseline at 10K frames.

\subsection{Results under the Official SpatialBench Evaluation Protocol}
\label{app:spatialbench-official}

As discussed in \cref{app:ate-normalization}, raw ATE aggregation can be dominated by a few large-scale outdoor datasets, obscuring trajectory quality across other domains; we therefore adopt radius-normalized ATE as the primary trajectory metric in the main paper. For completeness and reference, \cref{tab:app:spatialbench-official} reports pose results under the original SpatialBench Dense protocol \citep{peng2026spatialbenchspatialfoundationmodel} (109 scenes across 15 datasets, excluding Oxford Spires), retaining unnormalized ATE averaged over valid scenes. Under this protocol, Direct mode still surpasses all competing baselines on the scale-invariant AUC@30 metric (second only to our VO mode), while VO mode achieves both the highest AUC@30 ($0.7279$) and the lowest raw ATE ($2.01$) among all compared methods.

\begin{table}[!htbp]
  \caption{Pose results under the official SpatialBench Dense protocol (109 scenes, excluding Oxford Spires), using raw ATE. Best, second-best, and third-best results are shaded in progressively lighter red; second-best results are underlined.}
  \label{tab:app:spatialbench-official}
  \centering
  \small
  \setlength{\tabcolsep}{4pt}
  \begin{tabular*}{\columnwidth}{@{\extracolsep{\fill}}lccc@{}}
    \toprule
    Methods & Type & AUC@30$\uparrow$ & ATE$\downarrow$ \\
    \midrule
    DPVO & slam & 0.1671 & 4.79 \\
    VGGT-SLAM & slam & 0.6112 & 11.33 \\
    Droid-W & slam & 0.2141 & 2.98 \\
    \midrule
    TTT3R & ttt & 0.3253 & 19.61 \\
    Scal3R & ttt & 0.4802 & \thirdbest 2.40 \\
    LoGeR & ttt & 0.5513 & 5.22 \\
    \midrule
    InfiniteVGGT & online & 0.4159 & 26.80 \\
    Wint3R & online & 0.2034 & 28.08 \\
    LongStream-B & online & 0.2176 & 10.08 \\
    LongStream-W & online & 0.2944 & 5.77 \\
    LingBot-Map & online & \thirdbest 0.6249 & 3.27 \\
    HorizonStream & online & 0.4368 & 3.19 \\
    Abot-Recon-S & online & 0.4315 & 2.72 \\
    Abot-Recon-L & online & 0.4576 & \secondbest \underline{2.18} \\
    \midrule
    Ours, Direct & online & \secondbest \underline{0.6661} & 5.78 \\
    Ours, VO Mode & online & \best \textbf{0.7279} & \best \textbf{2.01} \\
    \bottomrule
  \end{tabular*}
\end{table}

\subsection{Intermediate Camera Supervision Analysis}
\label{app:intermediate-camera-supervision}

\begin{table*}[!t]
  \caption{Ablation on ICS placement, keeping the supervision formulation and overall auxiliary-loss weight fixed. Other settings align with \cref{tab:experiment:ablation}. Best, second-best, and third-best results are shaded in progressively lighter red; second-best results are underlined.}
  \label{tab:experiment:ics-ablation}
  \centering
  \normalsize
  \setlength{\tabcolsep}{4pt}
  \begin{tabular*}{\textwidth}{@{\extracolsep{\fill}}lcccccc@{}}
    \toprule
     & \multicolumn{2}{c} {Pose} & \multicolumn{2}{c} {Depth} & \multicolumn{2}{c} {Point Cloud}\\
    \cmidrule(r){2-3} \cmidrule(r){4-5} \cmidrule(r){6-7}
    ICS Layer(s) &AUC@30$\uparrow$  & $\mathrm{ATE}_{\mathrm{norm}}\downarrow$ & $\delta_{1.25}\uparrow$ & AbsRel$\downarrow$  & F-Score$\uparrow$ & CD$\downarrow$ \\
    \midrule
    6 (Default) &\best \textbf{0.4150} &\best \textbf{0.3844} &\best \textbf{0.8558} &\best \textbf{0.1682} &\best \textbf{0.2613} &\secondbest \underline{0.2526} \\
    4 &0.3532 &0.4269 &0.8370	&0.1897	& 0.1880	& 0.2732 \\
    8 &\thirdbest 0.3940 &\thirdbest 0.4016 &\thirdbest 0.8523 &\secondbest \underline{0.1691} &\thirdbest 0.2240 &\thirdbest 0.2657 \\
    6,8 &\secondbest \underline{0.4028} &\secondbest \underline{0.3944} &\secondbest \underline{0.8555} &\thirdbest 0.1698 &\secondbest \underline{0.2432} &\best \textbf{0.2513} \\
    \bottomrule
  \end{tabular*}
\end{table*}

To identify the most effective ICS placement, we vary only the supervised layer(s), keeping the loss formulation and all other settings consistent with those in \cref{tab:experiment:ablation}. Layer~6 achieves the best results on five of six metrics and outperforms layers~4 and~8 on all six (\cref{tab:experiment:ics-ablation}). At layer~4, features may not yet aggregate sufficient information to establish reliable geometric correspondences \citep{bratulic2025geometric}, making pose supervision premature and potentially counterproductive. At layer~8, supervision may enrich features with geometric information, but fewer downstream layers remain to benefit from this guidance \citep{lee2015deeplysupervised}.

Jointly supervising layers~6 and~8 yields intermediate results between the two single-layer configurations on four metrics, rather than providing mutual reinforcement. This suggests that averaging the auxiliary losses across multiple layers may lead to a compromise in representation learning instead of collaborative gains. Overall, the results favor layer~6 as our single default, validating the balance between feature maturity and downstream guidance.

\subsection{Additional Qualitative Comparisons}
\label{app:qualitative}

\begin{figure*}[!tp]
\centering
\includegraphics[width=\textwidth]{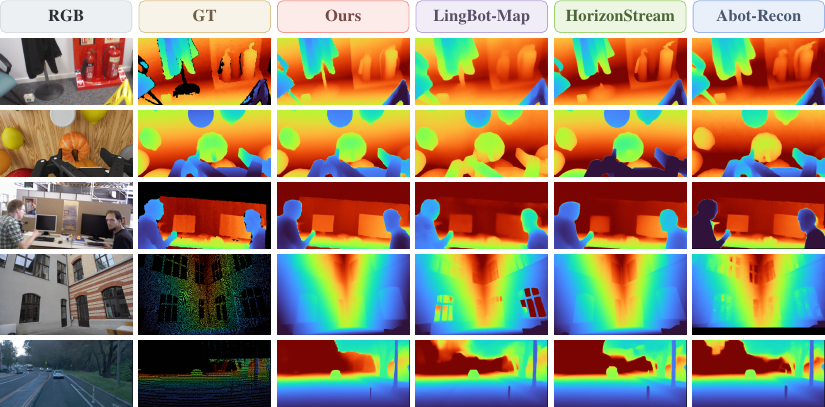}
\caption{Qualitative comparison of predicted depth maps. Columns from left to right show the input RGB image, GT, Ours, LingBot-Map, HorizonStream, and Abot-Recon. Rows from top to bottom correspond to 7Scenes, RoboLab, TUM, ETH3D, and Waymo.}
\label{fig:experiment:depth}
\end{figure*}

\begin{figure*}[!t]
\centering
\includegraphics[width=\textwidth]{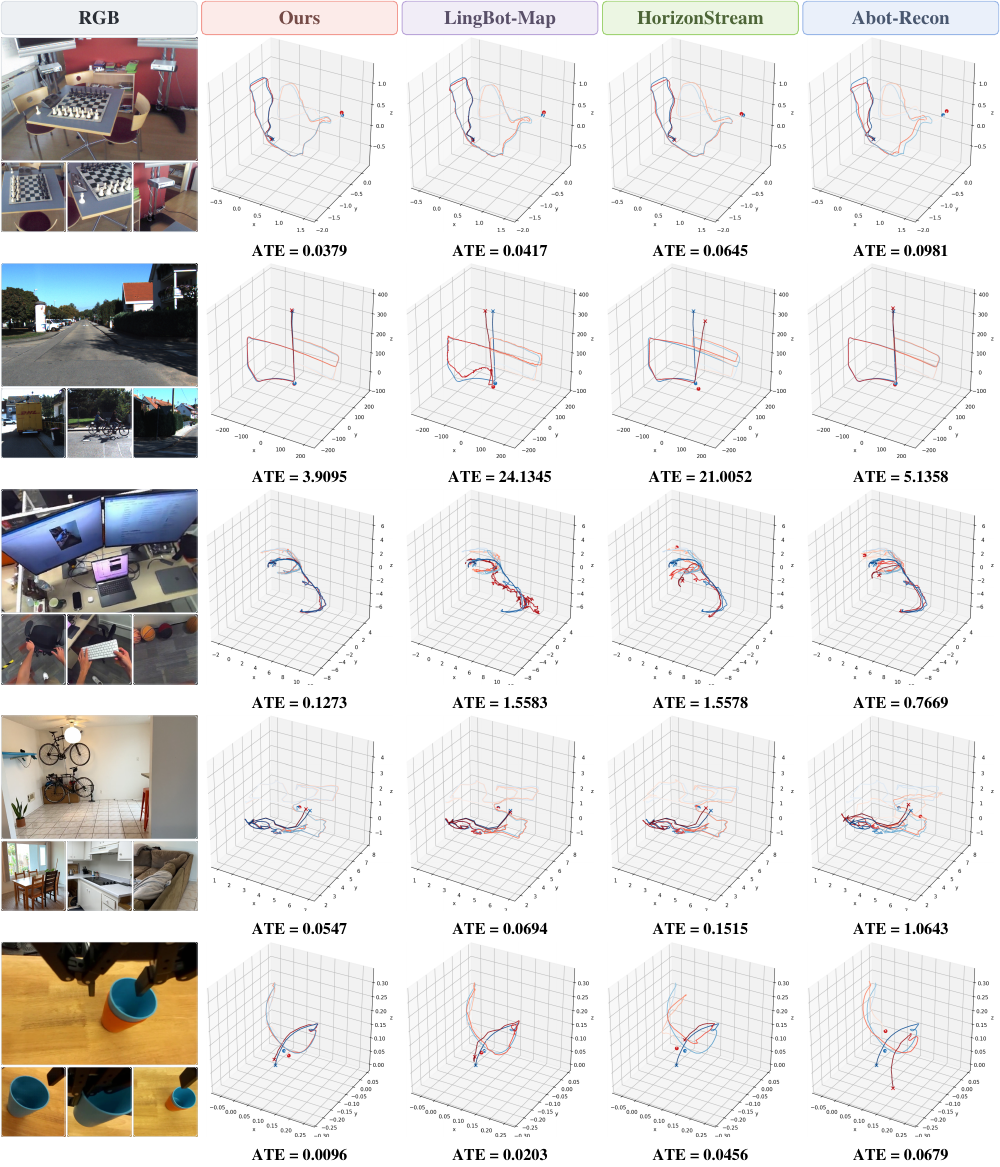}
\caption{Qualitative comparison of camera trajectories. Columns show a representative RGB frame, Ours, LingBot-Map, HorizonStream, and Abot-Recon. Rows show 7Scenes (1,000 frames), KITTI Odometry (1,381), Ropedia (1,447), ScanNet++ (397), and DROID (129). GT trajectories are \textcolor{blue}{blue} and predictions are \textcolor{red}{red}. Bold black numbers report ATE in the GT coordinate scale and are comparable within each row. Each method uses its most accurate inference mode.}
\label{fig:experiment:pose}
\end{figure*}

To complement the main-paper point-cloud examples (\cref{fig:experiment:pointcloud}) and aggregate evaluation (\cref{subsec:experiments:comparison}), we present qualitative comparisons of depth maps (\cref{fig:experiment:depth}), camera trajectories (\cref{fig:experiment:pose}), and additional point clouds with GT trajectory references (\cref{fig:app:pointcloud-extra}).

\textbf{Depth comparison.} \cref{fig:experiment:depth} compares predicted depth maps across five scenes. In these examples, Delta3R preserves fine structural details such as fire-hydrant piping (row~1), produces depth maps that more closely resemble GT in robotic manipulation (row~2) and human-interaction (row~4) scenes, and better recovers building facades with reflective glass (row~3). In urban driving (row~5), it produces fewer spurious sky artifacts.

\textbf{Trajectory comparison.} \cref{fig:experiment:pose} compares camera trajectories across indoor environments, urban driving, and robotic manipulation. Delta3R's trajectories closely follow GT across the displayed sequences with multiple turns. On the long KITTI Odometry (1,381 frames) and Ropedia (1,447 frames) sequences, it better preserves the overall path geometry than the displayed baselines. It achieves the lowest ATE among the displayed methods on all five sequences, reducing ATE by approximately $24\%$, $83\%$, and $53\%$ on KITTI Odometry, Ropedia, and DROID, respectively, relative to the best competing baseline on each sequence.

\textbf{Additional point-cloud examples.} \cref{fig:app:pointcloud-extra} compares reconstructions in four challenging scenarios. In urban driving (row~1), Delta3R reconstructs a road layout consistent with the dataset's GT trajectory. In multi-floor indoor traversal (row~2), it separates the two floors more clearly, whereas the displayed baselines show varying degrees of inter-floor overlap. Across the outdoor--indoor transition (row~3), it produces a more coherent reconstruction, with less indoor fragmentation than LingBot-Map, less building-surface ghosting than HorizonStream, and less apparent scale drift than Abot-Recon. In the natural scene (row~4), it shows less trajectory drift than HorizonStream and sharper reconstructed detail than LingBot-Map and Abot-Recon. The internet-video examples use GLOMAP-derived reference trajectories rather than ground-truth measurements and are intended as qualitative illustrations.

\begin{figure*}[!t]
\centering
\includegraphics[width=\textwidth,height=0.78\textheight,keepaspectratio]{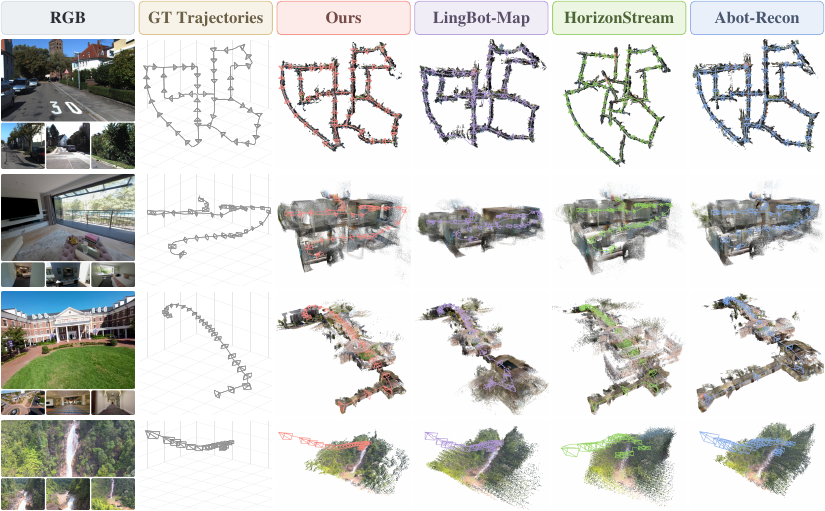}
\caption{Additional qualitative comparison of reconstructed trajectories and point clouds. Columns show four input RGB frames, reference trajectories (labeled GT Trajectories), Ours, LingBot-Map, HorizonStream, and Abot-Recon. Rows show KITTI Odometry 00 (1,514 frames), multi-floor indoor traversal (internet, 736), outdoor--indoor traversal (internet, 577), and a natural scene (internet, 590). Each method uses its most accurate inference mode. Predictions are Sim(3)-aligned to dataset GT in row~1 and GLOMAP-derived reference trajectories in rows~2--4 \citep{pan2024glomap}; the latter are not ground-truth measurements.}
\label{fig:app:pointcloud-extra}
\end{figure*}

\subsection{Training Data Mixture}
\label{app:data-mixture}

\textbf{Overview.}
We first train Delta3R on a broad multi-domain corpus and then continue training on a temporally ordered subset of the same corpus. \cref{tab:data-mixture-video,tab:data-mixture-unordered} list every source and its sampling percentage in each stage. The Style column indicates whether a source is real or synthetic, followed by a concise category label for indoor-only, outdoor-only, indoor and outdoor mixed, driving scenes, aerial imagery, object-centric captures, robotic manipulation, or game-rendered scenes. Synthetic sources account for roughly two-thirds of the sampling weight in each stage, with real sources accounting for the remainder.

\textbf{Mixture changes across two stages.} Stage~II excludes monocular sources and most unordered multi-view collections; among the sources in \cref{tab:data-mixture-unordered}, only temporally ordered sequences from BlendedMVS are retained. Sampling weights are redistributed among aerial imagery, driving scenes, robotic manipulation, and indoor and outdoor datasets with long trajectories (\cref{tab:data-mixture-video}), shifting training from short, diverse snippets towards longer, temporally coherent streams.

\begin{table*}[!t]
  \caption{Temporally ordered training sources and their normalized sampling weights in Stage~I and Stage~II, listed alphabetically. Style uses abbreviated category labels from the overview. $\dag$ marks internally rendered sources without published references: UE-Long, UE-Random, and BlenderObject.}
  \label{tab:data-mixture-video}
  \centering
  \small
  \renewcommand{\arraystretch}{0.96}
  \setlength{\tabcolsep}{4pt}
  \begin{tabular*}{\textwidth}{@{\extracolsep{\fill}}llccc@{}}
    \toprule
    Source & Style & Reference & Stage~I (\%) & Stage~II (\%) \\
    \midrule
A2D2 & Real / driving & \citep{geyer2020a2d2} & 0.37 & 1.19 \\
Aria Digital Twin & Synthetic / indoor & \citep{pan2023adt} & 2.44 & 2.20 \\
Aria Synthetic Env. & Synthetic / indoor & \citep{pan2024ase} & 4.78 & 4.27 \\
BEDLAM & Synthetic / game & \citep{black2023bedlam} & 0.35 & 0.36 \\
BEHAVIOR-1K & Synthetic / indoor & \citep{li2023behavior1k} & 0.96 & 1.27 \\
BlenderObject$^{\dag}$ & Synthetic / object & internal& 2.61 & 2.35 \\
CARD & Real / driving & \citep{Elazab_2026_CVPR} & 0.90 & 1.28 \\
CO3D & Real / object & \citep{reizenstein2021co3d} & 2.60 & 2.35 \\
DDAD & Real / driving & \citep{guizilini2020ddad} & 0.23 & 0.37 \\
DL3DV & Real / mixed & \citep{ling2024dl3dv} & 1.87 & 1.79 \\
DROID & Real / robotics & \citep{khazatsky2024droid} & 1.42 & 1.52 \\
DSEC & Real / driving & \citep{gehrig2021dsec} & 0.31 & 0.48 \\
GauUScene & Real / aerial & \citep{xiong2024gauuscene} & 0.08 & 0.13 \\
GTA-SfM & Synthetic / aerial & \citep{wang2020gtasfm} & 4.13 & 3.69 \\
Holo360D & Real / mixed & \citep{fan2026holo360d} & 0.48 & 0.47 \\
HyperSim & Synthetic / indoor & \citep{roberts2021hypersim} & 4.07 & 3.64 \\
KITScenes & Real / driving & \citep{schwarzkopf2026kitscenes} & 2.73 & 3.05 \\
KITTI-360 & Real / driving & \citep{liao2022kitti360} & 0.97 & 9.20 \\
MapFree & Real / outdoor & \citep{arnold2022mapfree} & 1.59 & 1.57 \\
MatrixCity & Synthetic / aerial & \citep{li2023matrixcity} & 3.38 & 3.73 \\
MidAir & Synthetic / aerial & \citep{fonder2019midair} & 3.70 & 3.99 \\
Mill 19 & Real / aerial & \citep{tancik2022meganerf} & 0.08 & 0.26 \\
MVS-Synth & Synthetic / game & \citep{huang2018deepmvs} & 4.78 & 4.27 \\
OmniGame & Synthetic / game & \citep{zhou2025omniworld} & 4.64 & 4.14 \\
PandaSet & Real / driving & \citep{xiao2021pandaset} & 1.91 & 1.89 \\
PanoCARLA & Synthetic / driving & \citep{song2026pvdepth} & 0.10 & 0.63 \\
PointOdyssey & Synthetic / game & \citep{zheng2023pointodyssey} & 0.24 & 0.26 \\
Rawmantic & Synthetic / mixed & \citep{rawmantic2026data} & 1.92 & 1.90 \\
SAIL-VOS & Synthetic / game & \citep{hu2021sailvos} & 1.95 & --- \\
ScanNet & Real / indoor & \citep{dai2017scannet} & 1.00 & 1.03 \\
ScanNet++ (DSLR) & Real / indoor & \citep{yeshwanth2023scannetpp} & 1.67 & 1.52 \\
ScanNet++ (DSLR+iPhone) & Real / indoor & \citep{yeshwanth2023scannetpp} & 1.42 & 1.30 \\
SceneNet & Synthetic / indoor & \citep{mccormac2017scenenetrgbd} & 1.20 & 1.10 \\
Spring & Synthetic / game & \citep{mehl2023spring} & 0.39 & 0.40 \\
TartanAir & Synthetic / mixed & \citep{wang2020tartanair} & 2.54 & 3.08 \\
TartanAir v2 & Synthetic / mixed & \citep{wang2020tartanair} & 2.99 & 3.80 \\
TartanGround & Synthetic / mixed & \citep{patel2025tartanground} & 2.99 & 4.44 \\
UAVScenes & Real / aerial & \citep{wang2025uavscenes} & 0.08 & 0.39 \\
UE-Long$^{\dag}$ & Synthetic / mixed & internal& 4.61 & 5.53 \\
UE-Random$^{\dag}$ & Synthetic / mixed & internal& 3.08 & 4.56 \\
UrbanScene3D & Real / aerial & \citep{lin2022urbanscene3d} & 0.09 & 0.14 \\
Virtual KITTI 2 & Synthetic / driving & \citep{cabon2020virtualkitti2} & 4.63 & 4.13 \\
Waymo Open (v2) & Real / driving & \citep{sun2020waymo} & 2.73 & 2.77 \\
WildRGB-D & Real / object & \citep{xia2024wildrgbd} & 2.60 & 2.35 \\
Xperience & Real / robotics & \citep{xperience_10m} & 0.35 & 0.44 \\
\bottomrule
  \end{tabular*}

\end{table*}

\begin{table*}[!tp]
  \caption{Unordered multi-view collections and monocular sources, listed in alphabetical order and with style labelled as in \cref{tab:data-mixture-video}. All sources are used in Stage~I; only BlendedMVS is retained in Stage~II, with ordered sampling. $\ddagger$ marks monocular sources, which contribute a single image per sample.}
  \label{tab:data-mixture-unordered}
  \centering
  \small
  \setlength{\tabcolsep}{4pt}
  \begin{tabular*}{\textwidth}{@{\extracolsep{\fill}}llccc@{}}
    \toprule
    Source & Style & Reference & Stage~I (\%) & Stage~II (\%) \\
    \midrule
3D Ken Burns$^{\ddagger}$ & Synthetic / mixed & \citep{niklaus2019kenburns} & 0.48 & --- \\
BlendedMVS & Real / aerial & \citep{yao2020blendedmvs} & 1.30 & 0.78 \\
EDEN$^{\ddagger}$ & Synthetic / outdoor & \citep{le2021eden} & 0.48 & --- \\
Habitat & Real / indoor & \citep{savva2019habitat} & 1.20 & --- \\
Matterport3D & Real / indoor & \citep{chang2017matterport3d} & 0.55 & --- \\
MegaDepth & Real / outdoor & \citep{li2018megadepth} & 0.95 & --- \\
MegaDepthX & Real / outdoor & \citep{li2026longtail} & 1.12 & --- \\
OmniObject3D & Synthetic / object & \citep{wu2023omniobject3d} & 2.61 & --- \\
SynScapes$^{\ddagger}$ & Synthetic / driving & \citep{wrenninge2018synscapes} & 0.48 & --- \\
Taskonomy & Real / indoor & \citep{zamir2018taskonomy} & 1.67 & --- \\
UnReal4K & Synthetic / mixed & \citep{tosi2021smdnets} & 0.73 & --- \\
UrbanSyn$^{\ddagger}$ & Synthetic / driving & \citep{gomez2023urbansyn} & 0.48 & --- \\
\bottomrule
  \end{tabular*}

\end{table*}

\subsection{Training Configuration}
\label{app:training-configuration}

\textbf{Architecture and Initialization.}
Our default model is initialized from the 1B VGGT-$\Omega$ checkpoint \citep{wang2026vggtomega}. It has 24 blocks, a hidden dimension of 1024, 16 attention heads, 16 register tokens, and a patch size of 16. FDA replaces the register-attention modules at blocks $\{2,6,9,14,20\}$, using four frames per recurrent update chunk. Both the backbone and camera head use a 64-frame causal sliding window and an 8-frame anchor prefix.

\textbf{Data Augmentation.} For each source, we sample a target aspect ratio uniformly from $[0.5,2.0]$ and rescale images to a total pixel count between $256\times256$ and $512\times512$. We apply random color jitter and grayscale conversion following \cite{hyworld2026}. With probability $0.5$, we use different crops for individual frames rather than a shared crop for the sequence. Depth and normal targets are post-processed with source-specific far-plane clamps and edge/depth-ratio masks to discard low-confidence pixels. Pseudo normals from MoGe-2 \citep{wang2026moge} and multi-view-consistent pseudo depths from InfiniDepth \citep{Yu_2026_CVPR} provide dense supervision where ground-truth geometry is unavailable. In Stage~I, temporally ordered samples are drawn with probability $0.9$ for datasets in \cref{tab:data-mixture-video}. Stage~II uses only ordered samples and permits scene repetition until the target length is reached, using \textit{foldback} (traversing back and forth) \citep{chen2026geometric}, \textit{cycle} (wrapping around), or \textit{ordered-segments} (concatenating locally neighbouring segments that satisfy continuity constraints on camera pose). For MatrixCity, we follow the sequencing strategy of \cite{chen2026geometric}.

\textbf{Two-stage Training.}
In Stage~I, we train for 50K iterations on the broad mixture of \cref{app:data-mixture}: a token-based sampler packs up to 48 views into at most 25K image tokens. Datasets with pose-only annotations are excluded from dense geometry losses. Starting from the Stage-I checkpoint, Stage~II trains for another 100K iterations on the video-only subset of the same corpus. Each sample contains 48--320 views and is capped at 160K image tokens. Stage~I adapts the pretrained model to causal attention, while Stage~II extends its training context to longer sequences.

\textbf{Optimization.}
We use AdamW with $\beta_1=0.9$, $\beta_2=0.95$, and $\epsilon=10^{-8}$. In Stage~I, the pretrained DINOv3 image encoder uses a learning rate of $5\times10^{-6}$, the newly added relative-camera residual modules use $10^{-4}$, and all other parameters, including the FDA replacement modules, use $5\times10^{-5}$. The weight decay is $0.02$. We linearly warm up for 5K steps and then apply cosine decay to $10\%$ of each peak rate. Stage~II uses learning rates of $5\times10^{-7}$ for the image encoder and $5\times10^{-6}$ for all remaining parameters, with weight decay $0.02$ and $0.1$, respectively, and a 10K-step warm-up followed by the same cosine decay. Parameters explicitly marked as no-decay are exempt from weight decay in both stages.

\textbf{Distributed Training.} Stage~I uses distributed data parallelism (DDP). Stage~II runs on 64 GPUs using fully sharded data parallelism (FSDP), with intra-node sharding and cross-node replication. We combine 8-way Ulysses sequence parallelism with 2-way frame context parallelism, allocating 16 GPUs per sample and forming four data-parallel replicas.

\textbf{Ablation protocol.}
All ablations use a pruned 12-layer backbone with hidden dimension 1024 and 16 heads, initialized from the corresponding pruned VGGT-$\Omega$ checkpoint. FDA modules at blocks $\{1,4,9\}$ use four-frame update chunks and are paired with ASA using a 16-frame causal window and a four-frame anchor prefix. Each variant is trained on 4 GPUs for 50K iterations with up to 48 views, a 25K-token budget, the Stage-I learning rates, and a 5K-step warm-up, and is evaluated on the same extended SpatialBench Dense suite.

\subsection{Training Loss Details}
\label{app:training-losses}

This section details the loss function and hyperparameter design. Variables with a hat denote predictions, and those without a hat denote supervision targets.

\textbf{Camera loss.}
We supervise the composed trajectory in \cref{eq:method:relative composition} with
\begin{equation}
\mathcal L_{\mathrm{cam}}
=\mathcal L_{\mathrm{cam\text{-}abs}}
+\mathcal L_{\mathrm{cam\text{-}rel}}.
\end{equation}
The absolute term follows standard camera regression \citep{wang2026vggtomega,chen2026geometric}: it applies $\ell_1$ losses to supervise the translation, quaternion and field-of-view predictions. 

For relative supervision, we follow the composition-aware objective of ABot-Recon \citep{han2026revisitinglocalcontextlonghorizon}. Let $\mathcal P=\{(i,j)\mid i<j,\ j-i\leq W_{\mathrm{rel}}\}$ denote the valid multi-gap pairs. We supervise each composed relative pose with
\begin{equation}
\begin{aligned}
&\mathcal L_{\mathrm{cam\text{-}rel}}=\frac{1}{|\mathcal P|}\sum_{(i,j)\in\mathcal P}\Bigl(\lambda_{\mathrm{rel}\text{-}t}\ell_{\mathrm{trans}}^{(i,j)}\\
&\quad+\alpha_{ij}\lambda_{\mathrm{rel}\text{-}R}\ell_{\mathrm{rot}}^{(i,j)}\Bigr),\quad\alpha_{ij}\propto(j-i)^{\gamma_{\mathrm{gap}}}.
\label{eq:app:camera relative loss}
\end{aligned}
\end{equation}
Here $\ell_{\mathrm{trans}}$ is a Huber loss with threshold $\delta=0.1$ after detached per-sequence scale alignment, and $\ell_{\mathrm{rot}}$ is the geodesic rotation error. We normalize all pair weights before reduction. The same objective supervises the intermediate prediction in \cref{eq:method:aux-loss}.

\textbf{Geometry losses.}
We retain the inherited loss definitions without restating them. Specifically, $\mathcal L_{\mathrm{dmap}}$ is the uncertainty-aware depth and gradient loss of VGGT-$\Omega$, and $\mathcal L_{\mathrm{pmap}}$ applies its point-map counterpart after unprojecting the predicted depth with the predicted camera \citep{wang2026vggtomega}. We augment these objectives with depth-to-normal consistency \citep{hyworld2026}, binary validity-mask supervision, and point-gradient matching \citep{knaebel2026surgeimprovedsurfacegeometry}:
\begin{equation}
\begin{aligned}
\mathcal L_{\mathrm{depth}}
&=\mathcal L_{\mathrm{dmap}}
+\lambda_{\mathrm{d2n}}\mathcal L_{\mathrm{d2n}}
+\lambda_{\mathrm{mask}}\mathcal L_{\mathrm{mask}},\\
\mathcal L_{\mathrm{point}}
&=\lambda_{\mathrm{pmap}}\mathcal L_{\mathrm{pmap}}
+\lambda_{\mathrm{pgm}}\mathcal L_{\mathrm{pgm}}.
\end{aligned}
\end{equation}
For real images, the normal targets in $\mathcal L_{\mathrm{d2n}}$ are provided by MoGe2 \citep{wang2026moge}; for synthetic data, they are derived from ground-truth depth.

\textbf{Hyperparameters.}
We use $\lambda_{\mathrm{cam}}=5$, $\lambda_{\mathrm{depth}}=\lambda_{\mathrm{point}}=1$, and $\lambda_{\mathrm{aux}}=0.5$ in \cref{eq:method:loss}. For relative camera regression, $\lambda_{\mathrm{rel}\text{-}t}=10$ and $\lambda_{\mathrm{rel}\text{-}R}=0.1$. We set $W_{\mathrm{rel}}=64$ and $\gamma_{\mathrm{gap}}=0.5$. The point-map term uses $\lambda_{\mathrm{pmap}}=1$. The added normal, mask, and point-gradient terms use unit weights; all inherited geometry-loss settings follow their cited formulations.

\clearpage
\endgroup

\end{document}